\documentclass[]{bytedance}

\usepackage{tgpagella}
\usepackage{mathpazo}
\usepackage{inconsolata}

\makeatletter
\renewcommand{\normalsize}{\@setfontsize\normalsize{10pt}{12pt}}
\renewcommand{\small}{\@setfontsize\small{9pt}{11pt}}
\renewcommand{\footnotesize}{\@setfontsize\footnotesize{9pt}{10pt}}
\renewcommand{\scriptsize}{\@setfontsize\scriptsize{7pt}{8pt}}
\renewcommand{\tiny}{\@setfontsize\tiny{6pt}{7pt}}
\renewcommand{\large}{\@setfontsize\large{12pt}{14pt}}
\renewcommand{\Large}{\@setfontsize\Large{14.4pt}{18pt}}
\renewcommand{\LARGE}{\@setfontsize\LARGE{17.28pt}{20pt}}
\renewcommand{\huge}{\@setfontsize\huge{20.74pt}{23pt}}
\renewcommand{\Huge}{\@setfontsize\Huge{24.88pt}{28pt}}
\makeatother
\normalsize
\renewcommand{\bffont}{}
\renewcommand{\sectionfont}{\large}
\renewcommand{\subsectionfont}{\normalsize}
\renewcommand{\titlefont}{\Large}
\DeclareMathSizes{10.5}{10}{7}{5}
\renewcommand{\authorfont}{\fontsize{10.5pt}{13pt}\selectfont}
\newcommand{\titleitemsep}{,\hspace{6pt}}
\renewcommand{\author}[2][]{\addtolist[#1]{#2}{\authorlist}{\authorformat}{\titleitemsep}}
\renewcommand{\affiliation}[2][]{\addtolist[#1]{#2}{\affiliationlist}{\affiliationformat}{\titleitemsep}}
\renewcommand{\contribution}[2][]{\addtolist[#1]{#2}{\contributionlist}{\contributionformat}{\titleitemsep}}
\renewcommand{\abstractinfont}{\normalsize}
\renewcommand{\abstractfont}{\large}
\renewcommand{\title}[1]{\newcommand{\titlelist}{\titlefont{\bfseries #1}}}
\titleformat*{\paragraph}{\bfseries}

\usepackage{amsmath}
\usepackage{amsfonts}
\usepackage{amssymb}
\usepackage{booktabs}
\usepackage{algorithm}
\usepackage{algpseudocode}
\usepackage{textcomp}
\usepackage{colortbl}
\usepackage{graphicx}
\usepackage{tikz}
\usetikzlibrary{arrows.meta}
\usepackage{xspace}
\newcolumntype{C}[1]{>{\centering\arraybackslash}p{#1}}

\definecolor{rowgray1}{HTML}{F2F3F5}
\definecolor{rowgray2}{HTML}{F2F3F5}
\definecolor{rowgray3}{HTML}{F2F3F5}
\definecolor{rowgray4}{HTML}{F2F3F5}
\definecolor{rowgray5}{HTML}{F2F3F5}

\definecolor{win}{HTML}{2E8B57}
\definecolor{VideopusDark}{HTML}{495063}
\definecolor{VideopusBlue}{HTML}{60729E}
\definecolor{VideopusSky}{HTML}{6D8DAF}
\definecolor{VideopusTeal}{HTML}{698F9A}
\definecolor{VideopusPurple}{HTML}{6B719F}
\definecolor{VideopusPlum}{HTML}{7C7582}
\definecolor{VideopusMauve}{HTML}{918A97}
\definecolor{BestResult}{HTML}{4A66AC}
\definecolor{SecondResult}{HTML}{5AA2AE}
\newcommand{\bestresult}[1]{\textcolor{BestResult}{\bfseries #1}}
\newcommand{\secondresult}[1]{\textcolor{SecondResult}{\bfseries #1}}
\lstdefinestyle{videoprompt}{
  basicstyle=\ttfamily\fontsize{7.2pt}{8.4pt}\selectfont,
  breaklines=true,
  breakindent=0pt,
  breakautoindent=true,
  columns=fullflexible,
  keepspaces=true,
  showstringspaces=false,
  upquote=true,
  tabsize=2
}
\tcbset{
  videopromptbase/.style={
    enhanced,
    breakable,
    listing only,
    boxrule=0.75pt,
    arc=2.5mm,
    outer arc=2.5mm,
    left=2.2mm,
    right=2.2mm,
    top=1.8mm,
    bottom=1.8mm,
    before skip=8pt,
    after skip=6pt,
    coltitle=black,
    fonttitle=\bfseries\fontsize{10pt}{12pt}\selectfont,
    lefttitle=2.2mm,
    righttitle=2.2mm,
    toptitle=1.1mm,
    bottomtitle=1.1mm,
    titlerule=0.55pt,
    listing options={style=videoprompt}
  },
  videopromptblue/.style={
    videopromptbase,
    colframe=VideopusDark,
    coltitle=VideopusDark,
    colback=VideopusBlue!4!white,
    colbacktitle=VideopusBlue!18!white
  },
  videopromptsky/.style={
    videopromptbase,
    colframe=VideopusDark,
    coltitle=VideopusDark,
    colback=VideopusSky!4!white,
    colbacktitle=VideopusSky!18!white
  },
  videopromptteal/.style={
    videopromptbase,
    colframe=VideopusDark,
    coltitle=VideopusDark,
    colback=VideopusTeal!4!white,
    colbacktitle=VideopusTeal!18!white
  },
  videopromptpurple/.style={
    videopromptbase,
    colframe=VideopusDark,
    coltitle=VideopusDark,
    colback=VideopusPurple!4!white,
    colbacktitle=VideopusPurple!18!white
  },
  videopromptplum/.style={
    videopromptbase,
    colframe=VideopusDark,
    coltitle=VideopusDark,
    colback=VideopusPlum!4!white,
    colbacktitle=VideopusPlum!18!white
  },
  videopromptmauve/.style={
    videopromptbase,
    colframe=VideopusDark,
    coltitle=VideopusDark,
    colback=VideopusMauve!4!white,
    colbacktitle=VideopusMauve!18!white
  },
  videopromptdark/.style={
    videopromptbase,
    colframe=VideopusDark,
    coltitle=VideopusDark,
    colback=VideopusDark!3!white,
    colbacktitle=VideopusDark!14!white
  }
}

\newcommand{\ours}{Videopus\xspace}

\newcommand{\colorours}{{\color[HTML]{4A66AC}\bfseries Videopus}\xspace}
\newcommand{\coloroursqwen}{\scalebox{0.95}{{\color[HTML]{4A66AC}\bfseries Videopus-Q27B}}\xspace}
\newcommand{\coloroursgemma}{\scalebox{0.95}{{\color[HTML]{4A66AC}\bfseries Videopus-G31B}}\xspace}
\title{\raisebox{-0.17em}{\includegraphics[height=1.08em]{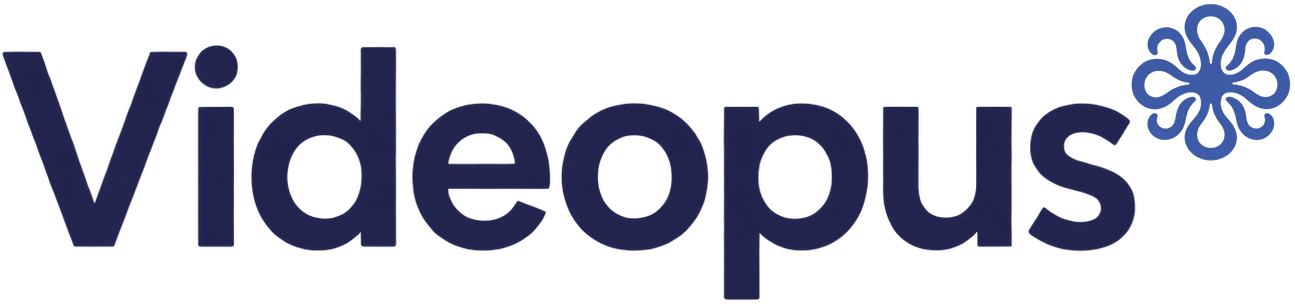}}: Parallel Multimodal Evidence Seeking for Long-Horizon Video Understanding}

\author[1,3,\ddagger]{Chengyu Fang}
\author[2]{Chunguang Qie}
\author[4,\ddagger]{Zhihan Yin}
\author[2]{Dongdong Yang}
\author[5]{\\Chunming He}
\author[2,\dagger]{Xing Zhou}
\author[3]{Xiu Li}
\author[1,\dagger]{Hengshuang Zhao}

\affiliation[1]{The University of Hong Kong}
\affiliation[2]{ByteDance Inc}
\makeatletter
\g@addto@macro\affiliationlist{,\\\affiliationformat[3]{Tsinghua University}\titleitemsep
  \affiliationformat[4]{Peking University}\titleitemsep
  \affiliationformat[5]{Duke University}}
\makeatother

\contribution[\dagger]{Corresponding author}
\contribution[\ddagger]{Work done during internship at ByteDance Inc.}

\abstract{
Long-horizon video understanding requires models to locate sparse evidence across extended timelines while preserving the visual detail needed for accurate reasoning. Existing agentic systems often inspect candidate intervals sequentially, repeatedly processing an interaction history. Moreover, local observations are usually summarized in text, making it difficult for the global reasoner to verify fine-grained visual details or connect evidence across intervals. We introduce \ours, a multi-agent framework in which an Orchestrator coordinates interval-specific Executors. It has two components. Parallel Task Spawn groups inspections derived from the same evidence state into a concurrently executable batch. Multimodal Evidence Aggregation returns structured local findings with a compact set of supporting visuals selected from each Executor's input. The Orchestrator uses this evidence to resolve ambiguous descriptions and compare objects or event stages across the video. Local perception remains interval-specific, while global reasoning operates over a compact, visually inspectable evidence state. \ours alternates parallel inspection with evidence-guided refinement. Across six video benchmarks, \ours consistently outperforms the state-of-the-art methods while reducing token use and sequential rounds and increasing persistent-context reuse across reasoning turns.
}

\checkdata[Code Repository]{\url{https://github.com/cnyvfang/Videopus}}

\begin{document}
\maketitle

\begin{figure}[ht]
\centering
\input{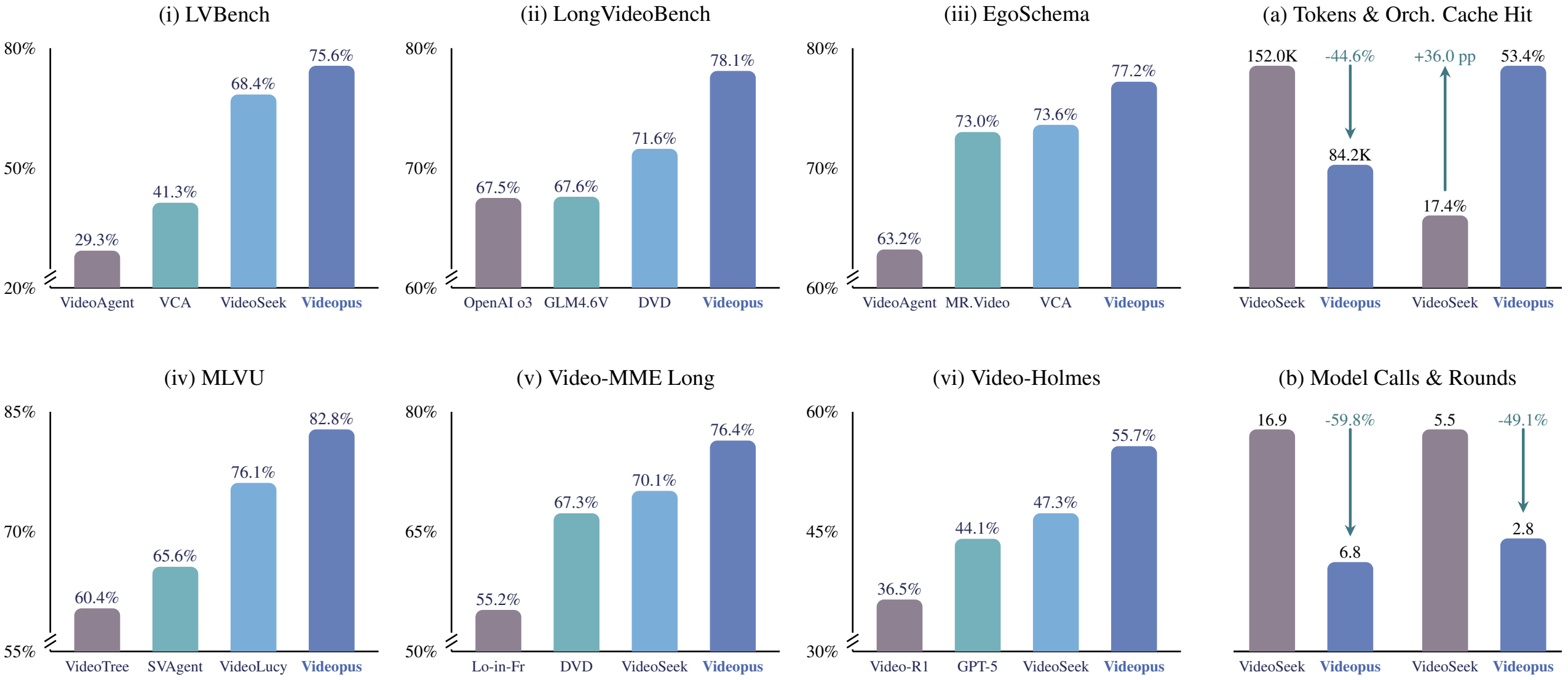}
\vspace{-3mm}
\caption{Panels (i)-(vi) report accuracy for representative methods; panels (a)-(b) report efficiency comparison on LVBench in average token use, Orchestrator cache hit, model calls, and round counts.}
\label{fig:benchmark-summary}
\vspace{-3mm}
\end{figure}

\vspace{-2mm}

\section{Introduction}

Long-horizon video understanding is fundamentally an evidence-allocation problem. Under a finite inference budget, a model must distribute perception across an extended timeline while preserving sufficient visual fidelity to resolve decisive local cues. These cues are often question-dependent and temporally sparse. An object-state change, a brief interaction, or an ordering relation may occupy only a few seconds of an hour-long video. Uniform sampling thus creates an inherent trade-off between temporal coverage and spatial detail. Broader coverage reduces the visual capacity available to each observation, while finer detail requires concentrating the budget on fewer time points. Simply extending the context is not sufficient, since sampling, compression, and irrelevant content can still obscure decisive visual evidence under fixed budgets~\citep{wang2025adaretake,wang2024needlemm,liu2024lost}.

Existing methods address this problem either by preprocessing the full video before reasoning or by acquiring evidence interactively. Preprocessing methods first segment and process the entire video to construct captions, embeddings, or hierarchical memories. This requires full video-wide computation regardless of which evidence the question ultimately needs, while the resulting representation is fixed before question-dependent reasoning begins. Interactive agents instead access the video on demand and progressively localize useful intervals~\citep{wang2024videoagent,lin2026videoseek,zhang2025dvd}. However, repeated tool calls often introduce serial orchestration, where each observation must return before the next search decision while the interaction history continues to grow. Even after useful intervals are located, local perception often reaches the global reasoner through captions or textual summaries~\citep{yang2026paravt}. Such text-only evidence can omit important visual attributes, hinder direct verification of ambiguous descriptions, and weaken entity correspondence across intervals.

These bottlenecks reinforce each other. Serial inspection forces the global reasoner to wait for each local observation before deciding what to inspect next, while text-only returns may still omit the fine-grained visual cues needed to resolve the question. Recovering missing cues then requires additional inspection rounds, further extending the interaction history and repeating global reasoning over prior evidence. Effective evidence acquisition should therefore combine parallel local inspection with selective visual return. Independent intervals can be processed concurrently, while a compact set of visuals allows the global reasoner to verify and compare their findings directly. This organization reduces serial interaction, repeated inspection, and token accumulation across reasoning cycles.

Based on this principle, we propose \ours, a multi-agent framework for evidence-grounded long-video understanding. A bounded global sampling first provides coarse temporal orientation across the full video. Conditioned on the question and current evidence state, the Orchestrator then issues a batch of self-contained inspection requests. Each request specifies a candidate interval, an inspection objective, and either coverage mode or detail mode. Coverage mode emphasizes temporal coverage and event localization, whereas detail mode preserves the visual fidelity needed to examine short, ambiguous moments. Executors process these requests concurrently and return compact findings with selected supporting visuals. Tasks within a round share the same pre-round evidence state and can therefore execute independently, while evidence-dependent adaptation occurs between rounds. The Orchestrator aggregates the outputs of the batch, assesses the joint evidence against the unresolved question, and either answers or launches a more targeted batch to resolve the remaining uncertainty.

\textbf{The main contributions of this work are threefold.}

(1) We introduce Parallel Task Spawn, which groups objective-specific interval inspections from a shared pre-round evidence state into concurrent batches. This design preserves evidence-dependent refinement across rounds while reducing sequential global decisions and repeated context processing.

(2) We introduce Multimodal Evidence Aggregation, which pairs compact local findings with selected source visuals from each Executor's input. This allows the Orchestrator to verify ambiguous descriptions, preserve appearance and state cues, and compare evidence across distant intervals.

(3) We evaluate \ours on six benchmarks spanning temporal, visual, and cross-segment reasoning tasks. \ours consistently outperforms the latest methods in average accuracy. Efficiency analyses further show that \ours requires fewer model calls, tokens, and reasoning rounds during inference.

\section{Related Work}

\textbf{Video Long-Context Management.}
Video language models extend image-language backbones to temporal inputs~\citep{lin2024videollava,zhang2024llavavideo}, while general-purpose VLMs support increasingly long multimodal contexts~\citep{gpt-4o,gemini2.5,bai2025qwen3vl}. Long videos nevertheless remain difficult to process at uniform fidelity. Sparse sampling can miss brief cues, whereas dense inputs introduce redundancy and dilute relevant evidence~\citep{wang2024needlemm,liu2024lost}. Compression and memory-based methods reduce this load through token compression, adaptive hierarchies, or structured long-term representations~\citep{song2024moviechat,wang2025videotree,wang2025adaretake,li2026videochatflash,long2025m3agent,lian2026mm-mem,chen2026memdreamer}. These designs reduce the active context, but later reasoning still depends on the information retained during compression, selection, or memory construction. Distributed processing offers another route by assigning different temporal regions to independent workers or sub-agents, reducing the context handled by each agent session~\citep{pang2025mr.video,yang2026paravt}. The resulting local evidence must then be aggregated for global reasoning, and visual details omitted when local observations are reduced to textual summaries are unavailable for later verification or cross-interval comparison.

\textbf{Adaptive Video Reasoning.}
End-to-end CoT and test-time scaling increase reasoning-time computation, while learned focusing adaptively allocates visual computation across the video~\citep{xie2025videomtr,wang2025videorts,wang2025videothinker,zhang2025rewatchr1,li2025videochatr1,feng2025videor1,ding2025videozoomer,ouyang2025conan,fu2025lover1}. Agentic methods make evidence acquisition part of inference. Some construct video-wide memories, captions, or searchable representations before question-specific reasoning~\citep{yeo2025worldmm,pang2025mr.video,zhang2025dvd,ma2025drvideo}. Processing the full video in advance incurs substantial preprocessing cost before the required evidence is known, while caption-based representations can omit visual details needed later. Other methods retrieve frames, documents, temporal intervals, or evolving memories on demand~\citep{wang2024videoagent,yang2025vca,guo2025logicinframes,lin2026videoseek,yin2025videoarm}, making evidence acquisition question-dependent without full-video preprocessing. Some agents search sequentially based on prior observations, with successive calls reprocessing a growing interaction history~\citep{yang2025longvt,zeng2026videoo3}. Structured multi-agent systems improve coordination across specialized reasoning roles~\citep{yang2026svagent,liu2026videomind}. Multi-clip reasoning further reduces serial dispatch through concurrent interval inspection~\citep{yang2026paravt}, but these calls return textual summaries without interval-specific objective guidance or source visuals for verification.

\section{Methodology}

\begin{figure}[!t]
\centering
\includegraphics[width=\linewidth]{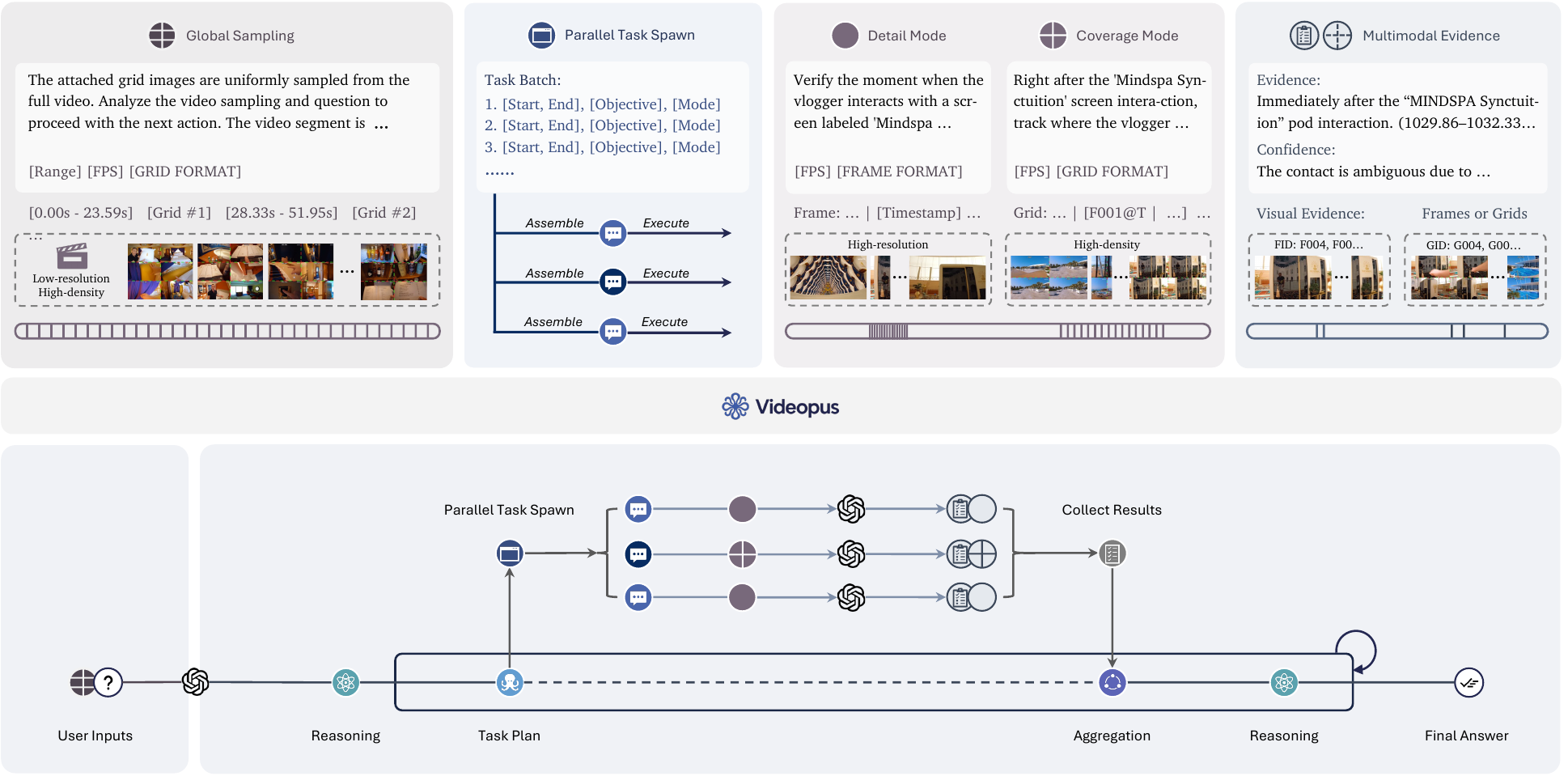}
\caption{\ours workflow. From a sparse overview, the Orchestrator forms interval-specific tasks and launches parallel inspections in coverage mode and detail mode. Executors return findings and source observations for batch aggregation before the Orchestrator answers or begins another round.}
\label{fig:pipeline}
\vspace{-3mm}
\end{figure}

Figure~\ref{fig:pipeline} shows the workflow of \ours. Given a video $V$ of duration $T$ and a question $Q$, the Orchestrator conditions on $Q$ and bounded global sampling $S(V)$ to identify missing evidence and its likely temporal location. At reasoning round $r$, it uses $\mathcal{H}_{<r}$ from earlier rounds to either return an answer $y$ or invoke Parallel Task Spawn to construct a batch of interval-specific inspections. Each inspection specifies a temporal interval, an inspection objective, and either coverage mode or detail mode for independent Executor processing. Executors process these requests in parallel and return structured findings together with selected source observations for global verification and comparison.

The Orchestrator maintains a persistent context containing the question, global sampling, and accumulated evidence across rounds. Each Executor receives only its interval-specific objective and sampled visual units in a temporary context that ends after execution. Multimodal Evidence Aggregation combines the batch of Executor outputs into a multimodal evidence state, which is then added to the persistent context. The Orchestrator assesses this updated evidence and either answers or begins a more targeted round based on the remaining uncertainty. This workflow combines parallel local perception with iterative evidence refinement. We define an image decoded from $V$ as a source frame and each model image input as a visual unit, which contains either one source frame or a grid of timestamped source frames. Both model-input and returned-evidence budgets are measured in visual units. Algorithm~\ref{alg:videopus} summarizes the synchronized round updates across the full inference trajectory.

\begin{algorithm}[t]
\caption{\ours inference with parallel inspection and multimodal evidence aggregation.}
\label{alg:videopus}
\begin{algorithmic}[1]
\setlength{\itemsep}{1pt}
\Require Video $V$, question $Q$, budgets $J,B_{\mathrm{glo}},B_{\mathrm{ret}},R_{\max}$
\State $S(V)\gets\Call{GlobalSampling}{V,J,B_{\mathrm{glo}}}$, $\mathcal{H}_{<1}\gets\varnothing$ \Comment{coarse temporal orientation}
\For{$r=1,\ldots,R_{\max}$}
    \State $d_r\gets\Call{Orchestrator}{Q,S(V),\mathcal{H}_{<r}}$ \Comment{answer required at $r=R_{\max}$}
    \State \textbf{if} $d_r$ is an answer $y$ \textbf{then return} $y$ \Comment{early stop or final-round answer}
    \State $\mathcal{B}_r\gets d_r$, where $\mathcal{B}_r=\{I_i=(\tau_i,o_i,m_i)\}_{i=1}^{K_r}$
    \ForAll{$I_i\in\mathcal{B}_r$ \textbf{in parallel}} \Comment{independent local inspections}
        \State $X_i\gets\mathrm{Sample}(V,\tau_i,m_i)$ \Comment{coverage grids or detail frames}
        \State $(E_i,U_i,A_i)\gets\mathrm{Exec}(o_i,X_i)$ \Comment{finding, reliability, selected IDs}
        \State $\mathcal{V}_i\gets\mathcal{R}(X_i,A_i,m_i)$, with $|\mathcal{V}_i|\leq B_{\mathrm{ret}}$ \Comment{selected source visuals}
    \EndFor
    \State $\mathcal{H}_r\gets\bigoplus_{i=1}^{K_r}[I_i,E_i,U_i,\mathcal{V}_i]$ \Comment{temporally ordered batch evidence}
    \State $\mathcal{H}_{<r+1}\gets[\mathcal{H}_{<r};\mathcal{H}_r]$ \Comment{append to persistent context}
\EndFor
\end{algorithmic}
\end{algorithm}

\subsection{Parallel Task Spawn}

\paragraph{Global Sampling and Task Construction.}
Initial planning requires broad temporal coverage before relevant evidence can be localized. Sparse frame inputs leave large temporal gaps, while textual summaries can discard visual cues needed for later search. We therefore uniformly sample $J$ timestamps from $[0,T)$ and pack the corresponding low-resolution source frames into at most $B_{\mathrm{glo}}$ chronological grids. Under a fixed visual-unit budget, this packing increases the number of observed timestamps at the cost of per-frame detail while preserving direct access to the visual content. The resulting global sampling $S(V)$ provides a question-independent visual reference for scene transitions, recurring activities, and their approximate temporal positions across the video. It remains accessible across reasoning rounds, allowing the Orchestrator to place newly acquired local evidence within the global timeline and identify candidate regions that require closer inspection. At round $r$, the Orchestrator constructs the next inspection batch conditioned on $Q$, $S(V)$, and $\mathcal{H}_{<r}$:
\begin{equation}
\mathcal{B}_r=
\left\{
I_i=
\left(\tau_i,o_i,m_i\right)
\right\}_{i=1}^{K_r},
\qquad
\tau_i\subseteq[0,T),\qquad
m_i\in\{\mathsf{coverage},\mathsf{detail}\},
\label{eq:inspection-batch}
\end{equation}
where $i$ indexes a task, $\tau_i$ is its temporal interval, $o_i$ is its inspection objective, and $m_i$ selects either coverage mode or detail mode. Each objective specifies the observable cue needed to resolve one uncertainty, such as an action, relation, text, or object-state change. The Orchestrator may inspect alternative locations for the same cue or seek complementary cues for one hypothesis. All requests use the same pre-round evidence and can therefore execute independently. Each objective carries the question-specific context needed to interpret local observations, so an Executor can identify the requested evidence within its assigned interval without accessing the global reasoning history.

\paragraph{Mode-Specific Inspection and Parallel Execution.}
Given a task $I_i$, its mode $m_i$ determines how the visual budget is allocated within $\tau_i$. The relevant uncertainty may concern insufficient temporal sampling or unclear spatial detail. A fixed observation configuration cannot adapt its allocation to these different needs, and higher resolution alone cannot recover events between sampled timestamps. Under the same visual-unit budget, our coverage mode packs more timestamped source frames into chronological grids, concentrating observations within $\tau_i$ to find relevant events and refine their temporal boundaries. The additional timestamps help distinguish nearby actions and follow event progression. Detail mode supplies fewer source frames as individual images, allocating more spatial capacity to small objects, scene text, and fine state changes that may be unclear in grids. A batch can combine coverage and detail requests when its objectives require different temporal and spatial evidence. Each request produces a mode-specific visual input, which the Executor inspects under the assigned objective to identify relevant observations and assess whether the requested cue is visible:
\begin{equation}
X_i=\mathrm{Sample}(V,\tau_i,m_i),\qquad
Z_i=\mathrm{Exec}(o_i,X_i),\qquad i=1,\ldots,K_r,
\label{eq:local-inspection}
\end{equation}
where $X_i$ contains the locally indexed visual units sampled for task $I_i$, and $Z_i$ is the resulting local inspection report. Executors process these tasks independently and concurrently. Each Executor operates on its assigned observations in a temporary context without cross-task communication. Grouping independent inspections before one global decision reduces serial orchestration and repeated context processing compared with deciding separately after each inspection. Appendix~\ref{app:token-round-tradeoff} analyzes how global input cost grows with reasoning rounds and accumulated evidence. The Orchestrator receives all reports before adapting its plan, so evidence-dependent decisions occur between rounds.

\subsection{Multimodal Evidence Aggregation}

\paragraph{Structured Multimodal Evidence.}
To support joint assessment of the parallel inspection results, each Executor structures its local report as $Z_i=(E_i,U_i,A_i)$, where $E_i$ describes the task-relevant evidence visible in its sampled observations, $U_i$ records qualitative reliability information such as visibility or sampling limitations, and $A_i$ contains identifiers of the input observations most relevant to the finding. The objective $o_i$ determines which observed cues are relevant to the requested inspection. When a cue remains unresolved, $U_i$ records the limitation to guide the next interval or mode choice. The identifiers in $A_i$ link each finding back to its Executor inputs, allowing selected source observations to accompany the textual report for direct verification by the Orchestrator.

\begin{figure*}[!t]
\centering
\includegraphics[width=\textwidth]{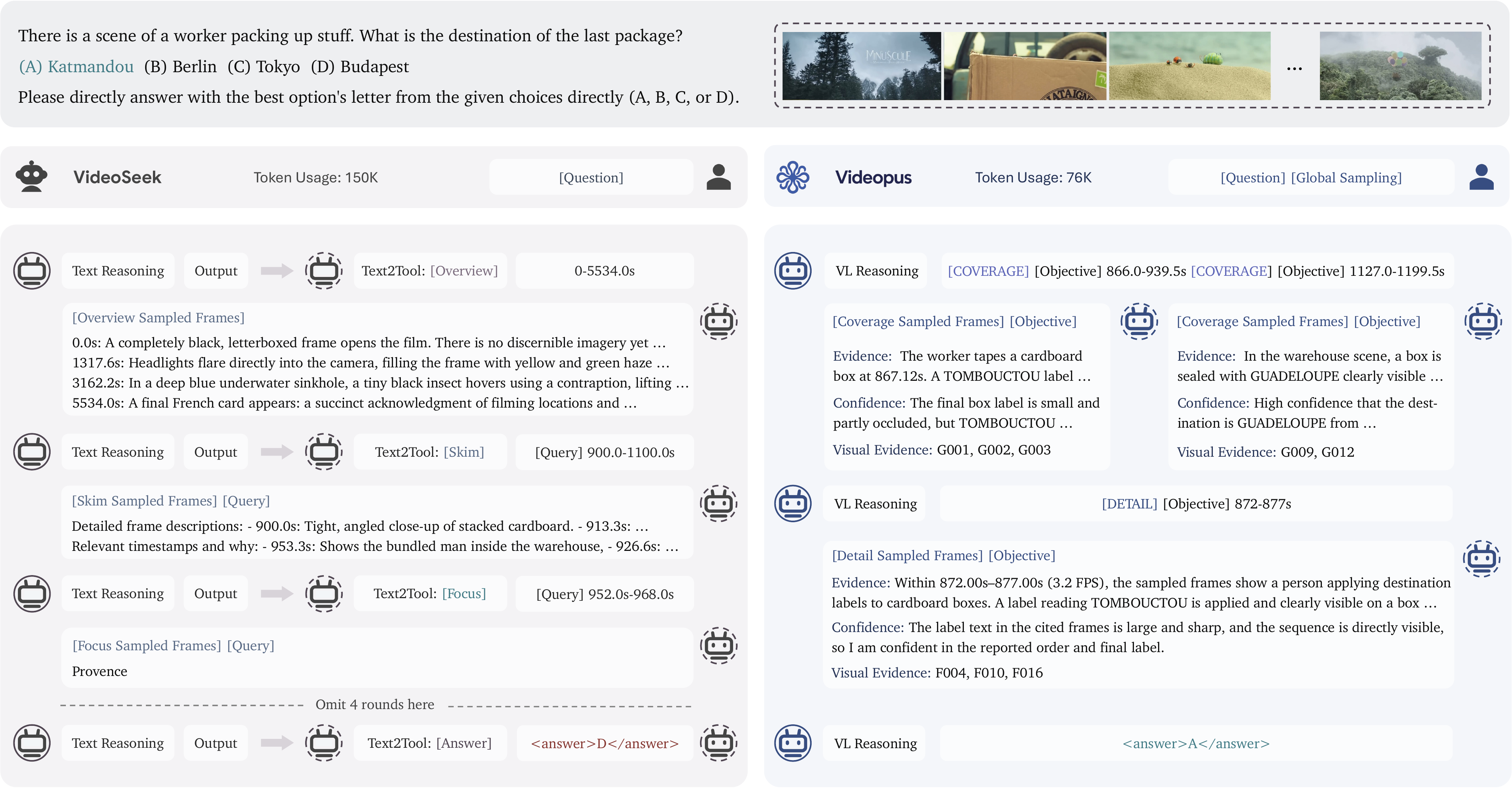}
\caption{Comparison of VideoSeek and \ours. The panels trace inspection path. Dashed and solid robots denote temporary and persistent contexts. The robot's eyes distinguish LLM and VLM.}
\label{fig:qualitative-comparison}
\vspace{-3mm}
\end{figure*}

\paragraph{Selective Aggregation and Refinement.}
Using the identifiers $A_i$ in each report, we retrieve the selected source observations as $\mathcal{V}_i=\mathcal{R}(X_i,A_i,m_i)$ in a mode-compatible format, with $|\mathcal{V}_i|\leq B_{\mathrm{ret}}$. Combining the reports with these observations yields the multimodal evidence for the current round:
\begin{equation}
\mathcal{H}_r=\bigoplus_{i=1}^{K_r}\left[I_i,E_i,U_i,\mathcal{R}(X_i,A_i,m_i)\right],
\qquad |\mathcal{V}_i|\leq B_{\mathrm{ret}},
\label{eq:multimodal-evidence-aggregation}
\end{equation}
where $\oplus$ orders reports by temporal interval and $B_{\mathrm{ret}}$ caps the returned visual units from each inspection. In detail mode, $\mathcal{V}_i$ contains individual frames; in coverage mode, it contains selected source grids so that each temporal anchor remains visible with its local neighborhood. Only these selected observations enter the persistent Orchestrator context, while the remaining inputs stay local to their Executors. Retaining $I_i$ associates each report and its selected visuals with the inspection objective and temporal interval, preserving their task and temporal context during aggregation.

After appending $\mathcal{H}_r$, the Orchestrator reassesses $Q$ using both the textual findings and their visual support. Textual reports convey the Executors' task-specific analysis, so the Orchestrator can focus on evidence integration and subsequent planning. The visuals let the Orchestrator compare appearance cues and establish entity correspondences across intervals inspected independently by different Executors. They also let it verify reported findings against source observations from each Executor's otherwise isolated local context. It returns $y$ when the evidence is sufficient; otherwise, the unresolved cues determine the next inspection batch, which may narrow a candidate interval, broaden the search, switch modes, or inspect another region. The cycle ends when the Orchestrator answers or, at $R_{\max}$, returns the answer best supported by the evidence accumulated across the full inference trajectory.

\section{Experiments}

\begin{table*}[!t]
\centering
\caption{LVBench, LongVideoBench, and EgoSchema accuracy by method type. ER, EU, Rea, KIR, Sum, and TG denote entity recognition, event understanding, reasoning, key-information retrieval, summarization, and temporal grounding. Blue and green identify the top two on\mbox{-}demand scores.}
\renewcommand{\arraystretch}{1.1}
\setlength{\tabcolsep}{6.5pt}
\resizebox{\textwidth}{!}{\begin{tabular}{l c ccccccc ccc}
\toprule
\multirow{2}{*}{\textbf{Methods}} & \multirow{2}{*}{\textbf{Venue}} & \multicolumn{7}{c}{\textbf{LVBench}} & \multicolumn{2}{c}{\textbf{LongVideoBench}} & \textbf{EgoSchema} \\
\cmidrule(lr){3-9} \cmidrule(lr){10-11} \cmidrule(lr){12-12}
& & \textbf{Avg.$\uparrow$} & \textbf{ER$\uparrow$} & \textbf{EU$\uparrow$} & \textbf{Rea$\uparrow$} & \textbf{KIR$\uparrow$} & \textbf{Sum$\uparrow$} & \textbf{TG$\uparrow$} & \textbf{Avg.$\uparrow$} & \textbf{Long$\uparrow$} & \textbf{Val$\uparrow$} \\
\midrule
\rowcolor{rowgray1} \multicolumn{12}{l}{\textit{Proprietary End-to-End VLMs}} \\
GPT-4o & Sys. Card'24 & 48.9 & 48.9 & 49.5 & 50.3 & 48.1 & 50.0 & 40.9 & 66.7 & 60.9 & 70.4 \\
Gemini-2.0-Flash & Blog'25 & 48.6 & 47.4 & 48.5 & 44.4 & 56.8 & 41.4 & 39.3 & -- & 45.7 & 71.2 \\
OpenAI-o3 & Sys. Card'25 & 57.1 & 57.6 & 56.4 & 50.8 & 62.9 & 67.2 & 46.8 & 67.5 & 60.6 & 63.2 \\
Seed1.5VL & Tech. Rep.'25 & 64.6 & 65.4 & 63.4 & 68.0 & 53.6 & 63.7 & 46.6 & -- & 74.4 & -- \\
\midrule
\rowcolor{rowgray2} \multicolumn{12}{l}{\textit{Open-Source End-to-End VLMs}} \\
Qwen3.5-35A3B & Blog'26 & 71.3 & 72.2 & 69.4 & 74.4 & 68.9 & 67.5 & 66.2 & -- & -- & -- \\
GLM-4.6V & Blog'25 & 59.5 & 58.8 & 59.2 & 69.7 & 57.8 & 61.8 & 53.9 & 67.6 & 58.7 & 68.8 \\
InternVL2.5-78B & Tech. Rep.'24 & 43.6 & 43.8 & 42.0 & 51.0 & 37.9 & 42.1 & 36.8 & -- & -- & -- \\
AdaRETAKE-72B & ACL Findings'25 & 53.3 & 53.0 & 50.7 & 54.7 & 62.2 & 37.9 & 45.5 & 67.0 & -- & -- \\
\midrule
\rowcolor{rowgray3} \multicolumn{12}{l}{\textit{Preprocessed Agentic Methods}} \\
VideoTree & CVPR'25 & 28.8 & 30.3 & 25.1 & 31.9 & 26.5 & 25.5 & 27.7 & -- & -- & 67.0 \\
MR.~Video & NeurIPS'25 & 60.8 & 59.8 & 57.4 & 57.7 & 71.4 & 50.0 & 58.8 & -- & 61.6 & 73.0 \\
DrVideo & CVPR'25 & -- & -- & -- & -- & -- & -- & -- & -- & -- & 66.4 \\
VideoLucy & NeurIPS'25 & 58.8 & 54.3 & 59.8 & 55.9 & 75.6 & 49.1 & 51.7 & -- & -- & -- \\
DVD & NeurIPS'25 & 74.2 & 73.4 & 73.3 & 70.7 & 80.4 & 74.1 & 72.3 & 71.6 & 68.6 & 76.6 \\
VSeek-GPT & ECCV'26 & 40.3 & -- & -- & -- & -- & -- & -- & -- & -- & -- \\
\midrule
\rowcolor{rowgray4} \multicolumn{12}{l}{\textit{On-Demand Agentic Methods}} \\
VideoAgent & ECCV'24 & 29.3 & 28.0 & 30.3 & 28.0 & 28.0 & \secondresult{36.4} & 29.3 & -- & -- & 63.2 \\
VCA & ICCV'25 & 41.3 & \secondresult{43.7} & \secondresult{40.7} & \secondresult{46.2} & \secondresult{37.8} & 27.3 & \secondresult{38.0} & -- & -- & \secondresult{73.6} \\
Logic-in-Frames & NeurIPS'25 & -- & -- & -- & -- & -- & -- & -- & -- & 58.0 & -- \\
VideoSeek & CVPR'26 & \secondresult{68.4} & -- & -- & -- & -- & -- & -- & -- & \secondresult{73.5} & -- \\
\colorours & -- & \bestresult{75.6} & \bestresult{73.3} & \bestresult{76.0} & \bestresult{69.2} & \bestresult{81.1} & \bestresult{82.8} & \bestresult{80.9} & \bestresult{78.1} & \bestresult{75.5} & \bestresult{77.2} \\
\bottomrule
\end{tabular}}
\label{tab:main-results}
\vspace{-3mm}
\end{table*}

\subsection{Implementation Details}
For the proprietary-agent evaluation, we adopt the same base model used by VideoSeek~\citep{lin2026videoseek}. Each Executor operates on its assigned temporal interval and inspection objective. Global sampling uses low-detail packed frames for dense temporal orientation, while coverage and detail modes allocate visual inputs according to their temporal and spatial requirements. Appendices~\ref{sec:benchmark} and~\ref{sec:comp_methods} specify evaluation protocols, baseline configurations, and result sources. Appendix~\ref{app:reproducibility} provides the model, API, session, visual-input, concurrency, and inference-time configuration details.

\begin{table*}[!t]
\centering
\caption{Accuracy on MLVU and Video-MME with benchmark-specific methods. M-Avg averages MLVU's multiple-choice tasks; Video-MME reports no-subtitle accuracy for short, medium, and long videos, with Average the macro-average across durations. Dashes denote unreported results.}
\renewcommand{\arraystretch}{1.1}
\begin{minipage}[t]{0.347\textwidth}
\centering
{\fontsize{7.22}{8.67}\selectfont\bfseries\strut MLVU}\\[3pt]
\setlength{\tabcolsep}{17.29pt}
\resizebox{\linewidth}{!}{\begin{tabular}{l c}
\toprule
{\bfseries Method} & {\bfseries M-Avg$\uparrow$} \\
\midrule
\rowcolor{rowgray1} \multicolumn{2}{l}{\textit{Proprietary End-to-End VLMs}} \\
GPT-4V & 49.2 \\
GPT-4o & 64.6 \\
\midrule
\rowcolor{rowgray2} \multicolumn{2}{l}{\textit{Open-Source End-to-End VLMs}} \\
LLaVA-OV-72B & 66.4 \\
Aria-25B & 70.6 \\
Oryx-1.5-32B & 72.3 \\
VideoLLaMA3-7B & 73.0 \\
VideoChat-Flash-7B & 74.7 \\
\midrule
\rowcolor{rowgray3} \multicolumn{2}{l}{\textit{Preprocessed Agentic Methods}} \\
VideoTree & 60.4 \\
SVAgent-8B & 65.6 \\
VideoLucy & 76.1 \\
\midrule
\rowcolor{rowgray4} \multicolumn{2}{l}{\textit{On-Demand Agentic Methods}} \\
Video-o3-7B & 72.1 \\
\colorours & \bestresult{82.8} \\
\bottomrule
\end{tabular}}
\end{minipage}
\hfill
\begin{minipage}[t]{0.638\textwidth}
\centering
{\fontsize{7.22}{8.67}\selectfont\bfseries\strut Video-MME (w/o subtitles)}\\[3pt]
\setlength{\tabcolsep}{12.82pt}
\resizebox{\linewidth}{!}{\begin{tabular}{l cccc}
\toprule
{\bfseries Method} & {\bfseries Short$\uparrow$} & {\bfseries Medium$\uparrow$} & {\bfseries Long$\uparrow$} & {\bfseries Average$\uparrow$} \\
\midrule
\rowcolor{rowgray1} \multicolumn{5}{l}{\textit{Proprietary End-to-End VLMs}} \\
GPT-4o & 80.0 & 70.3 & 65.3 & 71.9 \\
Gemini 1.5 Pro & 81.7 & 74.3 & 67.4 & 75.0 \\
\midrule
\rowcolor{rowgray2} \multicolumn{5}{l}{\textit{Open-Source End-to-End VLMs}} \\
AdaRETAKE-72B & 80.6 & 74.9 & 65.0 & 73.5 \\
InternVL2.5-78B & 82.8 & 70.9 & 62.6 & 72.1 \\
LLaVA-OV-72B & 76.7 & 62.2 & 60.0 & 66.3 \\
LLaVA-Video-72B & 81.4 & 68.9 & 61.5 & 70.6 \\
\midrule
\rowcolor{rowgray3} \multicolumn{5}{l}{\textit{Preprocessed Agentic Methods}} \\
VideoTree & 67.8 & 59.9 & 54.2 & 60.6 \\
VideoLucy & 78.6 & 72.1 & 66.8 & 72.5 \\
DVD & -- & -- & 67.3 & -- \\
\midrule
\rowcolor{rowgray4} \multicolumn{5}{l}{\textit{On-Demand Agentic Methods}} \\
Logic-in-Frames & \secondresult{71.9} & \secondresult{61.9} & 55.2 & \secondresult{63.0} \\
VideoSeek & -- & -- & \secondresult{70.1} & -- \\
\colorours & \bestresult{86.9} & \bestresult{83.0} & \bestresult{76.4} & \bestresult{82.1} \\
\bottomrule
\end{tabular}}
\end{minipage}
\label{tab:mlvu-videomme-results}
\end{table*}

\begin{table*}[!t]
\centering
\caption{Video-Holmes accuracy by reasoning category and overall. SR, IMC, TCI, TA, MHR, PAR, and CTI denote social reasoning, intention/motive chaining, temporal causal inference, timeline analysis, multimodal-hint reasoning, physical-anomaly reasoning, and core-theme inference, in order.}
\renewcommand{\arraystretch}{1.1}
\setlength{\tabcolsep}{13.68pt}
\centering
\resizebox{\textwidth}{!}{\begin{tabular}{l cccccccc}
\toprule
{\bfseries Method} & {\bfseries SR$\uparrow$} & {\bfseries IMC$\uparrow$} & {\bfseries TCI$\uparrow$} & {\bfseries TA$\uparrow$} & {\bfseries MHR$\uparrow$} & {\bfseries PAR$\uparrow$} & {\bfseries CTI$\uparrow$} & {\bfseries Overall$\uparrow$} \\
\midrule
\rowcolor{rowgray1} \multicolumn{9}{l}{\textit{Proprietary End-to-End VLMs}} \\
GPT-4o & 50.0 & 49.6 & 38.8 & 30.0 & 44.0 & 39.2 & 37.0 & 42.0 \\
Gemini 1.5 Pro & 52.1 & 48.2 & 34.4 & 26.0 & 39.2 & 46.4 & 38.9 & 41.2 \\
Gemini 2.5 Pro & 46.6 & 49.3 & 46.9 & 53.0 & 40.1 & 44.3 & 37.4 & 45.0 \\
Gemini 2.0 Flash & 41.8 & 33.7 & 23.1 & 20.5 & 30.1 & 26.8 & 33.7 & 30.6 \\
Gemini 2.0 Flash Thinking & 43.4 & 46.9 & 43.1 & 51.0 & 37.9 & 43.6 & 39.3 & 43.1 \\
GPT-5 (Base) & 47.2 & 43.4 & 40.6 & 53.5 & 46.3 & 38.1 & 39.6 & 44.1 \\
\midrule
\rowcolor{rowgray2} \multicolumn{9}{l}{\textit{Open-Source End-to-End VLMs}} \\
Qwen2.5-VL-32B & 43.2 & 44.2 & 31.5 & 51.0 & 36.4 & 31.4 & 32.2 & 38.4 \\
SEED-Bench-R1 & 42.8 & 35.1 & 25.6 & 40.5 & 29.2 & 29.9 & 32.6 & 33.5 \\
VideoChat-R1 & 42.1 & 38.8 & 24.5 & 39.5 & 29.5 & 27.8 & 29.3 & 33.0 \\
Video-R1 & 48.6 & 41.7 & 28.9 & 34.5 & 31.0 & 33.5 & 35.9 & 36.5 \\
\midrule
\rowcolor{rowgray4} \multicolumn{9}{l}{\textit{On-Demand Agentic Methods}} \\
VideoSeek & \secondresult{56.1} & \secondresult{43.8} & \secondresult{45.0} & \secondresult{54.5} & \secondresult{46.6} & \secondresult{43.3} & \secondresult{41.8} & \secondresult{47.3} \\
\colorours & \bestresult{63.4} & \bestresult{54.7} & \bestresult{57.5} & \bestresult{58.0} & \bestresult{54.8} & \bestresult{55.2} & \bestresult{46.7} & \bestresult{55.7} \\
\bottomrule
\end{tabular}}
\label{tab:video-holmes-results}
\vspace{-2mm}
\end{table*}

\subsection{Comparative Results}

Across the six benchmarks in Figure~\ref{fig:benchmark-summary} and Tables~\ref{tab:main-results}, \ref{tab:mlvu-videomme-results}, and \ref{tab:video-holmes-results}, \ours achieves the best overall score on every benchmark. The category-level results further reveal strong gains on tasks that depend on evidence distributed across time. On LVBench, \ours improves summarization and temporal grounding by 8.7 and 8.6 percentage points over the best reported baselines, respectively. On MLVU, it achieves the highest M-Avg of 82.8. It also achieves 78.1 overall accuracy on LongVideoBench and 76.4 on the long-video split of Video-MME. The pattern is particularly clear on Video-Holmes, where \ours improves temporal causal inference and physical-anomaly reasoning by 12.5 and 11.9 points over VideoSeek and raises the overall score by 8.4 points. These results are consistent with the design of \ours, which supports locating evidence across distant intervals, preserving visual cues for verification, and combining local findings for joint reasoning across distant intervals.

Figure~\ref{fig:qualitative-comparison} provides an example of this process. Parallel coverage inspections first surface competing destination labels from separated intervals, allowing several plausible locations to be examined within the same reasoning round. A subsequent detail inspection resolves the decisive local cue, while the selected supporting frames remain available to the Orchestrator for cross-interval comparison. VideoSeek instead follows a longer serial search and still selects the wrong destination. The example shows how Parallel Task Spawn expands temporal evidence acquisition, while Multimodal Evidence Aggregation preserves the source observations needed to verify and relate the resulting local findings.

\subsection{Ablation and Generalization Analysis}

All analyses in this subsection use the same fixed 20\% stratified subset of LVBench, comprising 310 questions sampled proportionally across its six categories while covering as many distinct videos as possible. Using the same subset enables paired comparisons across variants, while the main results in Table~\ref{tab:main-results} use the complete LVBench evaluation set for direct comparison with previous methods.

\paragraph{Open-Source Model Integration.}
We further evaluate the generality of \ours across backbone families using Qwen3.6-27B and Gemma4-31B. Under matched visual token budgets, integrating \ours improves average LVBench accuracy by 11.6 and 9.7 percentage points, respectively (Table~\ref{tab:oss-results} and Figure~\ref{fig:oss-integration}). Both backbones benefit on tasks requiring temporal localization and synthesis of evidence across the video. This pattern is consistent with the framework's use of parallel inspection to locate relevant observations and multimodal aggregation to support global reasoning. The gains across models with different baseline strengths support the applicability of \ours to both evaluated backbone families, extending the improvements observed in the proprietary-agent experiments.

\begin{table*}[!t]
\centering
\caption{Component ablations on the shared LVBench subset under fixed model and visual settings. Checkmarks retain and crosses remove the indicated component; MM and ACC denote multimodal and accuracy. Tokens and rounds are per-sample averages; the final row is the complete system.}
\renewcommand{\arraystretch}{1.1}
\setlength{\tabcolsep}{3pt}
\fontsize{8}{9}\selectfont
\begin{tabular*}{\textwidth}{@{\extracolsep{\fill}}cc cc cc cc ccc@{}}
\toprule
\multicolumn{2}{@{}c}{\hspace{-3.3pt}\textbf{Global Input}} &
\multirow{2}{*}{\raisebox{-1.5ex}{\shortstack{\textbf{Parallel}\\\textbf{Spawn}}}} &
\multirow{2}{*}{\raisebox{-1.5ex}{\shortstack{\textbf{Task-Spec.}\\\textbf{Objective}}}} &
\multicolumn{2}{c}{\textbf{Inspection Modes}} &
\multicolumn{2}{c}{\hspace{5pt}\textbf{MM Evidence}} &
\multicolumn{3}{c}{\textbf{Results}} \\
\cmidrule(l{2pt}r{2pt}){1-2}\cmidrule(l{2pt}r{2pt}){5-6}\cmidrule(l{2pt}r{2pt}){7-8}\cmidrule(l{2pt}r{2pt}){9-11}
\makebox[2.7em][c]{\textbf{Visual}} & \makebox[2.7em][c]{\textbf{Text}} & & & \textbf{Coverage} & \textbf{Detail} & \makebox[3.1em][c]{\textbf{Text}} & \makebox[3.1em][c]{\textbf{Visuals}} & \textbf{ACC$\uparrow$} & \textbf{Tokens$\downarrow$} & \textbf{Rounds$\downarrow$} \\
\midrule
\rowcolor{rowgray1} \multicolumn{11}{l}{\textit{Parallel Task Spawn}} \\
$\checkmark$ & $\times$ & $\times$ & $\checkmark$ & $\checkmark$ & $\checkmark$ & $\checkmark$ & $\checkmark$ & 73.9 & 87.5K & 3.3 \\
$\checkmark$ & $\times$ & $\checkmark$ & $\times$ & $\checkmark$ & $\checkmark$ & $\checkmark$ & $\checkmark$ & 77.1 & 92.0K & 3.1 \\
$\checkmark$ & $\times$ & $\checkmark$ & $\checkmark$ & $\times$ & $\checkmark$ & $\checkmark$ & $\checkmark$ & 76.1 & 88.6K & 2.9 \\
$\checkmark$ & $\times$ & $\checkmark$ & $\checkmark$ & $\checkmark$ & $\times$ & $\checkmark$ & $\checkmark$  & 74.8 & 79.0K & 2.6 \\
\midrule
\rowcolor{rowgray2} \multicolumn{11}{l}{\textit{Multimodal Evidence Aggregation}} \\
$\checkmark$ & $\times$ & $\checkmark$ & $\checkmark$ & $\checkmark$ & $\checkmark$ & $\times$ & $\checkmark$ & 75.5 & 87.5K & 3.1 \\
$\checkmark$ & $\times$ & $\checkmark$ & $\checkmark$ & $\checkmark$ & $\checkmark$ & $\checkmark$ & $\times$ & 75.8 & 76.3K & 2.8 \\
\midrule
\rowcolor{rowgray3} \multicolumn{11}{l}{\textit{Global Video Content}} \\
$\times$ & $\checkmark$ & $\checkmark$ & $\checkmark$ & $\checkmark$ & $\checkmark$ & $\checkmark$ & $\checkmark$ & 73.2 & 101.9K & 4.0 \\
$\checkmark$ & $\times$ & $\checkmark$ & $\checkmark$ & $\checkmark$ & $\checkmark$ & $\checkmark$ & $\checkmark$ & 77.7 & 77.3K & 2.7 \\
\bottomrule
\end{tabular*}
\label{tab:component-ablation}
\end{table*}

\begin{figure*}[!t]
\centering
\begin{minipage}[t]{0.66\textwidth}
\centering
\captionof{table}{LVBench accuracy for open-source backbones evaluated end to end and within \ours under matched visual budgets.}
\label{tab:oss-results}
\renewcommand{\arraystretch}{1.1}
\setlength{\tabcolsep}{6.8pt}
\resizebox{\linewidth}{!}{\begin{tabular}{l ccccccc}
\toprule
\textbf{Methods} & \textbf{Avg.$\uparrow$} & \textbf{ER$\uparrow$} & \textbf{EU$\uparrow$} & \textbf{Rea$\uparrow$} & \textbf{KIR$\uparrow$} & \textbf{Sum$\uparrow$} & \textbf{TG$\uparrow$} \\
\midrule
Qwen3.6-27B & 56.8 & 57.0 & 61.2 & 52.5 & 50.0 & 66.7 & 50.0 \\
Gemma4-31B & 61.3 & 63.7 & 55.8 & 72.5 & 63.8 & 66.7 & 54.5 \\
\midrule
\coloroursqwen & 68.4 & 68.9 & 70.5 & 65.0 & 69.0 & 75.0 & 68.2 \\
\coloroursgemma & 71.0 & 71.1 & 69.8 & 70.0 & 74.1 & 83.3 & 68.2 \\
\bottomrule
\end{tabular}}
\end{minipage}\hfill
\begin{minipage}[t]{0.315\textwidth}
\vspace{0pt}
\centering
\caption{Average LVBench accuracy for both backbone pairs.}
\resizebox{\linewidth}{!}{\definecolor{OSSChartDark}{HTML}{242852}\definecolor{OSSChartOurs}{HTML}{4A66AC}\definecolor{OSSChartBarOurs}{HTML}{4A66AC}\definecolor{OSSChartQwen}{HTML}{9D90A0}\definecolor{OSSChartGemma}{HTML}{5AA2AE}\definecolor{OSSChartGain}{HTML}{3F7882}\newcommand{\OSSAvgBar}[4]{\pgfmathsetmacro{\ossbarheight}{1.70*(#2-52)/22}\path[fill=#3,draw=white,line width=0.4pt]
    (#1-0.30,0) -- (#1+0.30,0)
    -- ([yshift=-2pt]#1+0.30,\ossbarheight)
    arc[start angle=0,end angle=90,radius=2pt]
    -- ([xshift=2pt]#1-0.30,\ossbarheight)
    arc[start angle=90,end angle=180,radius=2pt] -- cycle;
  \draw[draw=black,line width=0.5pt]
    (#1-0.30,0) -- (#1+0.30,0);
  \node (#4) [font=\scriptsize,text=black,anchor=base,inner sep=0pt]
    at (#1,\ossbarheight+0.06) {#2};
}\newcommand{\OSSGainArrow}[4]{\pgfmathsetmacro{\osstallheight}{1.70*(#3-52)/22}\pgfmathsetmacro{\ossgainlabelx}{max(#2,0.55)}\draw[draw=OSSChartGain,line width=0.75pt,line cap=round,
    -{Stealth[length=3.2pt,width=3.0pt]}]
    ([yshift=2.7pt]#1.north) -- (#2,\osstallheight);
  \node[font=\scriptsize,
    text=OSSChartGain,anchor=base,inner sep=0pt]
    at (\ossgainlabelx,\osstallheight+0.06) {+#4 pp};
}\begin{tikzpicture}[yscale=1.050,every node/.style={text=OSSChartDark}]
  \path[use as bounding box] (-0.45,-0.53) rectangle (4.50,1.80);
  \draw[draw=black,line width=0.5pt] (0,0) -- (4.35,0);
  \draw[draw=OSSChartDark,line width=0.5pt] (0,0) -- (0,1.70);
  \node[font=\scriptsize,anchor=east] at (-0.08,0) {52};
  \node[font=\scriptsize,anchor=east] at (-0.08,0.85) {63};
  \node[font=\scriptsize,anchor=east] at (-0.08,1.70) {74};
  \draw[white,line width=1.5pt] (0,0.02) -- (0,0.18);
  \draw[draw=OSSChartDark,line width=0.5pt] (-0.06,0.035) -- (0.06,0.105);
  \draw[draw=OSSChartDark,line width=0.5pt] (-0.06,0.095) -- (0.06,0.165);
  \OSSAvgBar{0.45}{56.8}{OSSChartQwen}{ossQwenValue}
  \OSSAvgBar{1.55}{68.4}{OSSChartBarOurs}{ossQwenOursValue}
  \OSSAvgBar{2.85}{61.3}{OSSChartGemma}{ossGemmaValue}
  \OSSAvgBar{3.95}{71.0}{OSSChartBarOurs}{ossGemmaOursValue}

  \OSSGainArrow{ossQwenValue}{0.45}{68.4}{11.6}
  \OSSGainArrow{ossGemmaValue}{2.85}{71.0}{9.7}

  \node[font=\scriptsize,anchor=base,inner sep=0pt]
    at (0.45,-0.26) {Qwen3.6};
  \node[font=\scriptsize,anchor=base,inner sep=0pt]
    at (0.45,-0.54) {27B};
  \node[font=\scriptsize\bfseries,text=OSSChartOurs,anchor=base,inner sep=0pt]
    at (1.55,-0.26) {Videopus};
  \node[font=\scriptsize\bfseries,text=OSSChartOurs,anchor=base,inner sep=0pt]
    at (1.55,-0.54) {Q27B};
  \node[font=\scriptsize,anchor=base,inner sep=0pt]
    at (2.85,-0.26) {Gemma4};
  \node[font=\scriptsize,anchor=base,inner sep=0pt]
    at (2.85,-0.54) {31B};
  \node[font=\scriptsize\bfseries,text=OSSChartOurs,anchor=base,inner sep=0pt]
    at (3.95,-0.26) {Videopus};
  \node[font=\scriptsize\bfseries,text=OSSChartOurs,anchor=base,inner sep=0pt]
    at (3.95,-0.54) {G31B};
\end{tikzpicture} }
\label{fig:oss-integration}
\end{minipage}
\end{figure*}

\paragraph{Evidence Acquisition Ablations.}
Table~\ref{tab:component-ablation} isolates the main components. Replacing visual global sampling with a text-only initialization produces the longest trajectories and highest token use, showing that coarse visual orientation reduces later effort to reconstruct the global timeline. Without Parallel Task Spawn, the Orchestrator plans one inspection per round and replans after each result. Accuracy drops by 3.8 percentage points, while tokens rise from 77.3K to 87.5K and rounds from 2.7 to 3.3. Task-specific objectives improve inspection efficiency by reducing both token use and reasoning rounds while maintaining strong accuracy. Detail mode contributes more to accuracy, whereas coverage mode improves search efficiency through denser local temporal inspection.

\paragraph{Evidence Aggregation Ablations.}
Table~\ref{tab:component-ablation} demonstrates that textual findings and returned source visuals both contribute to Multimodal Evidence Aggregation. Removing textual findings reduces accuracy from 77.7 to 75.5 and increases both token use and reasoning rounds, indicating that these abstractions guide subsequent reasoning. Removing returned visuals reduces accuracy to 75.8 despite slightly lowering token use, showing the value of source observations for verification and cross-interval comparison. Textual findings summarize the relevant evidence, while source visuals preserve appearance, state, and other cues that may be lost in textual descriptions. Their combination supports both compact evidence transfer and visually grounded reasoning within the Orchestrator.

\paragraph{Inference Budget Ablations.}
Table~\ref{tab:budget-ablation} examines the visual-return cap $B_{\mathrm{ret}}$ and reasoning-round cap $R_{\max}$. The effect of $B_{\mathrm{ret}}$ is nonmonotonic: $B_{\mathrm{ret}}=1$ returns too little visual evidence and leads to additional reinspection, whereas $B_{\mathrm{ret}}=5$ increases context without improving accuracy. The default $B_{\mathrm{ret}}=3$ provides sufficient source evidence for reliable verification while keeping the returned context compact. The round budget shows a related trade-off. Raising the cap to eight sharply reduces forced answers and improves accuracy, whereas extending it to twelve raises token use and lowers accuracy despite a small further reduction in forced answers. The default $R_{\max}=8$ balances reasoning headroom with total inference cost, while early termination allows simpler cases to finish in fewer rounds. Together, these budgets regulate how much evidence is retained and how long refinement continues, linking local inspection choices to the total cost of evidence verification.

\begin{table*}[!t]
\centering
\caption{Budget ablations on the LVBench subset. Panels (a) and (b) vary the Executor visual-return cap $B_{\mathrm{ret}}$ and reasoning-round cap $R_{\max}$, respectively. ACC denotes accuracy; Per Exec. Returned is the mean visual units returned per Executor, while tokens and rounds are per-sample averages.}
\renewcommand{\arraystretch}{1.1}
\fontsize{8}{9}\selectfont
\begin{minipage}[t]{0.48\textwidth}
\centering
\textbf{\strut (a) Number of returned visual units}\\[4pt]
{\fontsize{8}{9}\selectfont
\setlength{\tabcolsep}{2.5pt}\begin{tabular*}{\linewidth}{@{\extracolsep{\fill}}ccccc@{}}
\toprule
\textbf{$B_{\mathrm{ret}}$} & \textbf{ACC$\uparrow$} & \textbf{Per Exec. Returned} & \textbf{Tokens$\downarrow$} & \textbf{Rounds$\downarrow$} \\
\midrule
1 & 74.5 & 0.9 & 93.7K & 3.1 \\
3 & 77.7 & 1.9 & 77.3K & 2.7 \\
5 & 75.8 & 2.2 & 87.9K & 2.8 \\
\bottomrule
\end{tabular*}
}
\end{minipage}
\hfill
\begin{minipage}[t]{0.48\textwidth}
\centering
\textbf{\strut (b) Maximum reasoning rounds}\\[4pt]
{\fontsize{8}{9}\selectfont
\setlength{\tabcolsep}{2pt}\begin{tabular*}{\linewidth}{@{\extracolsep{\fill}}lcccc@{}}
\toprule
\textbf{$R_{\max}$} & \textbf{2} & \textbf{4} & \textbf{8} & \textbf{12} \\
\midrule
ACC$\uparrow$ & 74.2 & 75.5 & 77.7 & 76.5 \\
Forced Ans. (\%)$\downarrow$ & 27.1 & 10.6 & 1.9 & 1.6 \\
Tokens$\downarrow$ & 69.1K & 78.1K & 77.3K & 88.3K \\
\bottomrule
\end{tabular*}
}
\end{minipage}
\label{tab:budget-ablation}
\end{table*}

\subsection{Inference Cost and Efficiency Analysis}
\label{sec:inference-cost}

\begin{figure*}[!t]
\centering
\includegraphics[width=\textwidth]{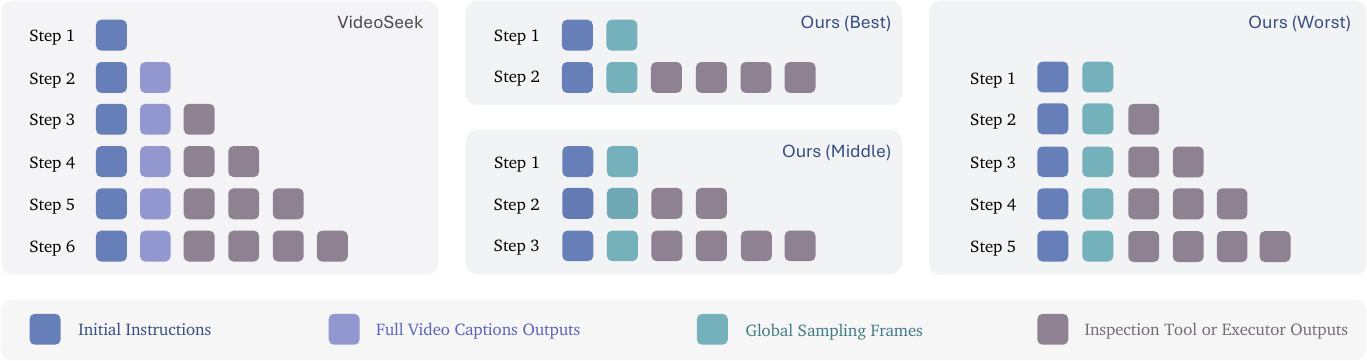}
\caption{Stepwise Orchestrator inputs for VideoSeek and three \ours trajectories. Colors denote initial instructions, full-video captions, global frames, and accumulated inspection outputs. Parallel inspections consolidate evidence into fewer rounds, reducing repeated processing of shared context.}
\label{fig:token-efficiency}
\end{figure*}

Panels (a) and (b) of Figure~\ref{fig:benchmark-summary} compare \ours with VideoSeek on the full LVBench evaluation using the same base model. Relative to VideoSeek, \ours reduces average model calls from 16.9 to 6.8, global rounds from 5.5 to 2.8, and total token use from 151{,}961 to 84{,}213, corresponding to reductions of 59.8\%, 49.1\%, and 44.6\%, respectively. Its Orchestrator cache-hit rate also rises from 17.4\% to 53.4\%. Parallel Task Spawn groups independent inspections within the same Orchestrator round, reducing serial global decisions and shortening the reasoning chain. Figure~\ref{fig:token-efficiency} shows how this translates into token savings. Each new input includes the initial instructions, global frames, and accumulated evidence from earlier rounds. Fewer rounds therefore repeat this shared context fewer times, while the higher cache-hit rate reflects greater persistent-context reuse across turns. Appendix~\ref{app:token-round-tradeoff} analyzes repeated context processing.

\section{Conclusion}

We introduced \ours, a multi-agent framework for long-video understanding that couples parallel inspection and multimodal reasoning. In Parallel Task Spawn, globally sampled visual inputs provide the Orchestrator with an overview of the video to locate candidate regions and plan targeted inspection subtasks. These independent subtasks run concurrently, using coverage or detail mode to gather evidence at the temporal and spatial granularity required by each inspection objective. Multimodal Evidence Aggregation integrates their structured findings with supporting visual evidence, allowing the Orchestrator to verify local interpretations, connect evidence across intervals, and use the accumulated evidence to guide further inspection. Experiments demonstrate strong benchmark performance, reduced inference costs, and consistent improvements across multiple backbone models.

\clearpage

\bibliographystyle{plainnat}
\bibliography{main}

\clearpage
\appendix

\section{Reproducibility Details}
\label{app:reproducibility}

We use Azure model services for all proprietary-agent evaluations. Each case has an independent session\_id and a persistent account that preserves its dialogue context. Conversations use the OpenAI Response API. Both the Orchestrator and all Executors use the \texttt{gpt-5-2025-08-07} model version under one shared configuration. All benchmarks and agent roles use the same API interface.

Table~\ref{tab:default-inference-config} summarizes the default visual input configuration used across benchmarks. The reported counts refer to the visual units supplied to the model: grid counts are used for packed temporal inputs, while image counts are used for individual observations in detail mode. Resolution limits preserve aspect ratio and downsample only when an input exceeds the stated bounds. We use eight concurrent Executors. Each Executor returns at most three selected visual units. Selections of the same visual unit are deduplicated before the return cap and across rounds. Inference is capped at eight reasoning steps, while evidence-based early termination lets simpler cases finish before that cap is reached.

\begin{table*}[!t]
\centering
\caption{Default setting for the global sampling and coverage and detail inspection modes. }
\renewcommand{\arraystretch}{1.1}
\setlength{\tabcolsep}{6.5pt}
\begin{tabular}{>{\raggedright\arraybackslash}m{0.19\textwidth} >{\raggedright\arraybackslash}m{0.16\textwidth} >{\raggedright\arraybackslash}m{0.55\textwidth}}
\toprule
\textbf{Input mechanism} & \textbf{Mode} & \textbf{Configuration} \\
\midrule
Global Sampling & Not applicable & Up to 1 FPS and 64 temporal grids in a $3\times2$ layout; up to 512 pixels per dimension; low visual detail \\
\midrule
Inspection tool & Coverage mode & Up to 16 grids per range in a $2\times2$ layout; 1024-pixel long side and 512-pixel short side; high visual detail \\
\midrule
Inspection tool & Detail mode & Up to 16 individual images per range over at most 16 seconds; 1024-pixel long side and 512-pixel short side; high visual detail. Longer requests fall back to coverage mode \\
\bottomrule
\end{tabular}
\label{tab:default-inference-config}
\end{table*}

\section{Benchmarks}
\label{sec:benchmark}
We evaluate \ours on six complementary long-video benchmarks. LVBench uses 30- to 120-minute videos to test entity recognition, event understanding, reasoning, key-information retrieval, summarization, and temporal grounding~\citep{lvbench}. LongVideoBench tests interleaved video-language understanding with evidence distributed over extended temporal ranges~\citep{longvideobench}. Video-MME covers diverse domains and durations; we use the no-subtitle setting to assess visual evidence acquisition~\citep{videomme}. MLVU combines holistic comprehension with localized event recovery~\citep{mlvu}, EgoSchema targets high-level intent and temporal reasoning in long-form egocentric videos~\citep{egoschema}, and Video-Holmes tests complex reasoning over distributed visual clues~\citep{cheng2025videoholmes}. Together, they cover temporal coverage, fine-grained discrimination, cross-segment integration, and high-level reasoning. We report M-Avg for MLVU and duration-wise no-subtitle accuracy for Video-MME; its Average macro-averages the three duration splits when available. Dashes denote unreported results, and panels use benchmark-specific methods.

Videopus receives questions and video. Its final option letter is scored against the reference answer. As common protocol, LongVideoBench includes dataset-provided subtitles. The other five benchmarks use neither subtitles nor additional video captions. We use no automatic speech recognition. The visual sampling, evidence-return budget, and reasoning-round limit are fixed across benchmarks unless varied in an ablation. Appendices~\ref{app:reproducibility} and~\ref{app:instruction-design} provide the inference settings and prompts.

The main LVBench comparison and cost analysis use the full set. EgoSchema results use its validation split. Unless evaluated on full LVBench, LVBench ablations and open-source comparisons use a fixed 20\% subset of 310 questions, stratified across six task categories to maximize video coverage.

\section{Compared Methods and Sources}
\label{sec:comp_methods}
Across the result tables, proprietary end-to-end baselines include GPT-4V, GPT-4o, Gemini 1.5 Pro, Gemini 2.0 Flash and its Thinking variant, Gemini 2.5 Pro, OpenAI o3, GPT-5, and Seed1.5VL~\citep{openai2023gpt4v,gpt-4o,geminiteam2024gemini15,google2025gemini20,gemini2.5,openai2025o3,openai2025gpt5,guo2025seed15vl}. Open-source end-to-end baselines include Qwen3.5-35A3B, GLM-4.6V, InternVL2.5, AdaRETAKE-72B, LLaVA-OV-72B, LLaVA-Video, Aria, Oryx, VideoLLaMA3, VideoChat-Flash, Qwen2.5-VL, SEED-Bench-R1, VideoChat-R1, and Video-R1~\citep{qwen2026qwen35,zai2025glm46v,chen2024Internvl2.5,wang2025adaretake,li2025llavaonevision,zhang2024llavavideo,li2024aria,liu2024oryx,zhang2025videollama3,li2026videochatflash,bai2025qwen25vl,chen2025seedbenchr1,li2025videochatr1,feng2025videor1}. Preprocessed or memory-based agents include VideoTree, MR.~Video, DrVideo, VideoLucy, DVD, VSeek-GPT, and SVAgent~\citep{wang2025videotree,pang2025mr.video,ma2025drvideo,zuo2025videolucy,zhang2025dvd,goel2026vseek,yang2026svagent}; on-demand agents include VideoAgent, VCA, Logic-in-Frames, Video-o3, and VideoSeek~\citep{wang2024videoagent,yang2025vca,guo2025logicinframes,zeng2026videoo3,lin2026videoseek}. The open-source integration additionally uses Qwen3.6-27B and Gemma4-31B as two alternative model backbones for cross-family evaluation~\citep{qwen2026qwen36,gemmateam2026gemma4}.

Main comparisons use published accuracies under the reported configurations. On Video-MME and MLVU, VideoTree uses GPT-4 reasoning and EVA-CLIP-8B clustering. Its captioner is LLaVA-1.6-7B for Video-MME long and LLaVA-OneVision-7B for short/medium and MLVU~\citep{wang2025videotree}. On EgoSchema, DrVideo combines GPT-4 agents, LaViLa captions, and LLaVA-NeXT-7B for key-frame augmentation~\citep{ma2025drvideo}. DVD uses o3 for reasoning and frame inspection, with GPT-4.1 for LVBench captioning and GPT-4.1-mini elsewhere. Its LVBench result uses no auxiliary audio transcripts~\citep{zhang2025dvd}. MR.~Video pairs GPT-4o reasoning with Gemini-2.0-Flash perception and captioning~\citep{pang2025mr.video}, while VideoLucy pairs DeepSeek-R1 reasoning with Qwen2.5-VL-7B captioning~\citep{zuo2025videolucy}. VSeek-GPT uses GPT-5.2 for reasoning and ViCLIP for video indexing and retrieval~\citep{goel2026vseek}. SVAgent-8B uses Qwen3-VL-8B with SigLIP-SO400M features for frame selection~\citep{yang2026svagent}.

For VideoAgent and VideoTree on LVBench and EgoSchema, we use the GPT-4o reproductions reported by VCA, with Qwen2-VL captioning and EVA-CLIP-8B visual features~\citep{yang2025vca}. VCA uses GPT-4o for both exploration and reward scoring without auxiliary models~\citep{yang2025vca}. Logic-in-Frames uses YOLO-World for keyframe search. We report its InternVL2.5-78B variant with eight frames on LongVideoBench long and its GPT-4o variant with 32 frames on Video-MME~\citep{guo2025logicinframes}. VideoSeek uses GPT-5 for reasoning and visual inspection. We use its published results on LVBench and Video-MME long without subtitles, the LongVideoBench long validation split with dataset-provided subtitles, and Video-Holmes. The same study provides the 384-frame GPT-5 baseline on Video-Holmes~\citep{lin2026videoseek}.

\section{Discussion of Related Video Agents}
\label{app:related-agent-discussion}
VideoSeek's textual overview can lose visual cues. Skim and Focus share a frame cap, making long-range sampling sparse, while serial calls repeatedly process growing histories~\citep{lin2026videoseek}. Route2Look dynamically selects among global browsing, temporal grounding, and semantic retrieval according to the query's evidence requirements~\citep{wang2026routing}. MR.~Video uses MapReduce for video-wide captioning and segment analysis~\citep{pang2025mr.video}. ParaVT supports parallel inspection but uses generic summarization objectives and fixed sampling, returning text that limits direct cross-interval visual verification~\citep{yang2026paravt}.

Videopus retains a global visual overview. Parallel Task Spawn plans objective-specific inspections from a shared evidence state. Under a bounded visual budget, densely sampled temporal grids locate brief events, while individual high-resolution frames verify details. Executors run concurrently in isolated contexts, with global evidence updated only after batch completion, reducing sequential reasoning rounds and repeated context processing. Multimodal Evidence Aggregation returns structured findings, reliability information, and selected source visuals for direct verification and cross-interval reasoning. The returned evidence guides subsequent targeted inspection and refinement.

\section{Further Discussion on Inference Token Efficiency}
\label{app:token-round-tradeoff}

Table~\ref{tab:component-ablation} shows that richer evidence and parallel inspection can reduce total token use over the full inference trajectory. Global visual sampling provides richer temporal and visual information than compressed segment-level captions, yet leads to fewer reasoning rounds and lower overall token use. Compared with sequential inspection, Parallel Task Spawn reduces average reasoning rounds and total token use over the inference trajectory. These results show that minimizing the cost of individual operations does not necessarily minimize the total token cost of iterative long-video reasoning.

This behavior follows from iterative LLM inference: each Orchestrator round reprocesses fixed inputs and accumulated evidence, introducing repeated input-token cost that grows with the retained context. Global sampling reduces the need to reconstruct coarse temporal structure through later inspections, while Parallel Task Spawn allows the Orchestrator to assess evidence from multiple parallel inspections in a single reasoning round. Both shorten the reasoning trajectory and reduce this repeated input cost. For $R_{\mathrm{ins}}$ inspection batches and $R$ reasoning rounds, the global input cost is
\begin{equation}
1\leq R=1+R_{\mathrm{ins}}\leq R_{\max},\qquad
C_{\mathrm{global}}=
\sum_{r=1}^{R}
\left(
C_0+\lvert\mathcal{H}_{<r}\rvert_{\mathrm{tok}}
\right),
\label{eq:round-token-cost}
\end{equation}
where $C_0$ is the token cost of the fixed Orchestrator input, including $Q$ and $S(V)$, and $\lvert\mathcal{H}_{<r}\rvert_{\mathrm{tok}}$ counts prior evidence tokens. When global sampling suffices to answer, $R_{\mathrm{ins}}=0$ and $R=1$. Total tokens also include Executor input and output tokens and Orchestrator output tokens across rounds.

The visual-return ablation shows a related trade-off. Returning too little source evidence can leave ambiguities unresolved and trigger further inspection, whereas returning too much enlarges the persistent context supplied to later reasoning rounds. The intermediate return budget in Table~\ref{tab:budget-ablation}(a) therefore retains sufficient visual evidence for verification without unnecessary context growth. Together with the component ablations in Table~\ref{tab:component-ablation}, these results show that inference efficiency should be considered over the complete reasoning trajectory rather than at isolated steps. The results on LVBench in Section~\ref{sec:inference-cost} and the context flows in Figure~\ref{fig:token-efficiency} further illustrate this system-level effect.

\section{Design of Global Sampling and Inspection Modes}
\label{app}

\textbf{Global Sampling.} Existing video overviews either use sparser individual frames that preserve more per-frame spatial detail~\citep{ouyang2025conan} or return captions and textual summaries as global observations~\citep{zhang2025dvd,lin2026videoseek}. The former leaves larger temporal gaps, while the latter compresses visual evidence into text, potentially omitting fine attributes and preventing direct verification of ambiguous descriptions. For global search, observing more timestamps is often more useful than preserving fine spatial detail at a few frames, since higher resolution cannot recover events between sampled timestamps. We therefore pack low-resolution frames into chronological $3\times2$ grids, so each input unit carries six temporal observations. This trades per-frame clarity for denser temporal sampling while retaining visual observations for the planner. The resulting temporal coverage helps identify candidate intervals for subsequent event localization and visual verification.

\textbf{Coverage and Detail Modes.} Local inspection has two distinct needs: refining event timing and verifying fine visual evidence. Methods with fixed inspection parameters~\citep{yang2026paravt} use the same observation pattern for different uncertainties, while coarse-to-fine methods~\citep{lin2026videoseek} inspect visual details using higher-resolution frames. Higher resolution alone cannot recover events between sampled timestamps. We therefore introduce separate coverage and detail modes. Under the same visual budget, coverage packs up to 64 frames into $2\times2$ grids, while detail supplies up to 16 individual frames. Coverage concentrates more timestamps within the selected interval to distinguish nearby events and refine temporal boundaries. Detail preserves full images for frames, allocating more spatial capacity to small objects, scene text, and fine attributes that may be unclear in grids.

\section{More Visualization Results}
\label{app:more-visualization-results}

This section provides additional qualitative results of \ours across different video types and reasoning scenarios. The examples visualize how the Orchestrator identifies relevant temporal intervals, dispatches targeted inspections, and integrates returned multimodal evidence across reasoning rounds. They further illustrate how parallel evidence acquisition and source-linked visual evidence support localization, verification, and cross-interval reasoning when relevant evidence is temporally sparse.

\paragraph{Cross-Interval Count Verification.}

\begin{figure}[H]
\centering
\includegraphics[width=\textwidth]{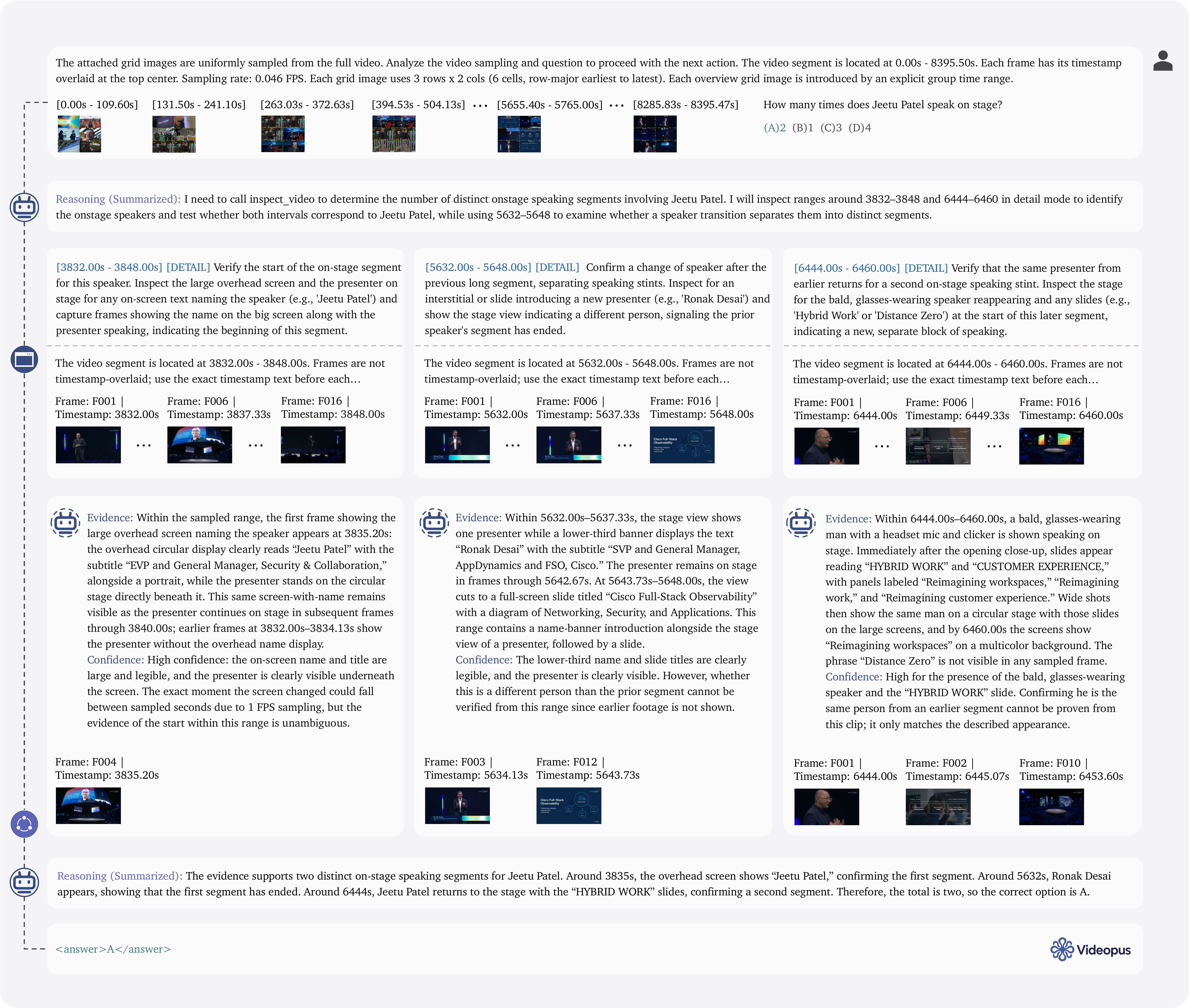}
\caption{Counting disjoint speaking segments in a 2.33-hour video. Three parallel detail-mode inspections return source observations from separate intervals, which the Orchestrator compares within one reasoning round to establish that Jeetu Patel speaks in two distinct segments (option A).}
\label{fig:additional-visualization}
\end{figure}

Figure~\ref{fig:additional-visualization} presents a counting question that requires both speaker identification and segment separation. The three detail-mode inspections target complementary evidence needs. One anchors Jeetu Patel through the on-screen title, another verifies a later speaker change, and the third checks whether he reappears in a subsequent interval. Because all inspections are constructed from the same pre-round evidence state and do not depend on intermediate results from one another, Parallel Task Spawn executes them concurrently within a single acquisition round.

The returned evidence forms an identity-boundary-recurrence chain across intervals. The on-screen Jeetu Patel title establishes the first speaking segment, the appearance of Ronak Desai confirms a boundary after it, and the later presenter provides a recurrence candidate. However, the final interval identifies the accompanying slides rather than the presenter, so its textual finding alone cannot verify that the later speaker is Jeetu Patel. Multimodal Evidence Aggregation preserves the returned source visuals, allowing the Orchestrator to compare the later presenter with the earlier named appearance and complete the cross-interval identity association. The combined evidence therefore establishes distinct speaking segments within the same round, without requiring an additional refinement step.

\paragraph{Cross-Interval Fighter-Identity Verification.}

\begin{figure}[t]
\centering
\includegraphics[width=\textwidth]{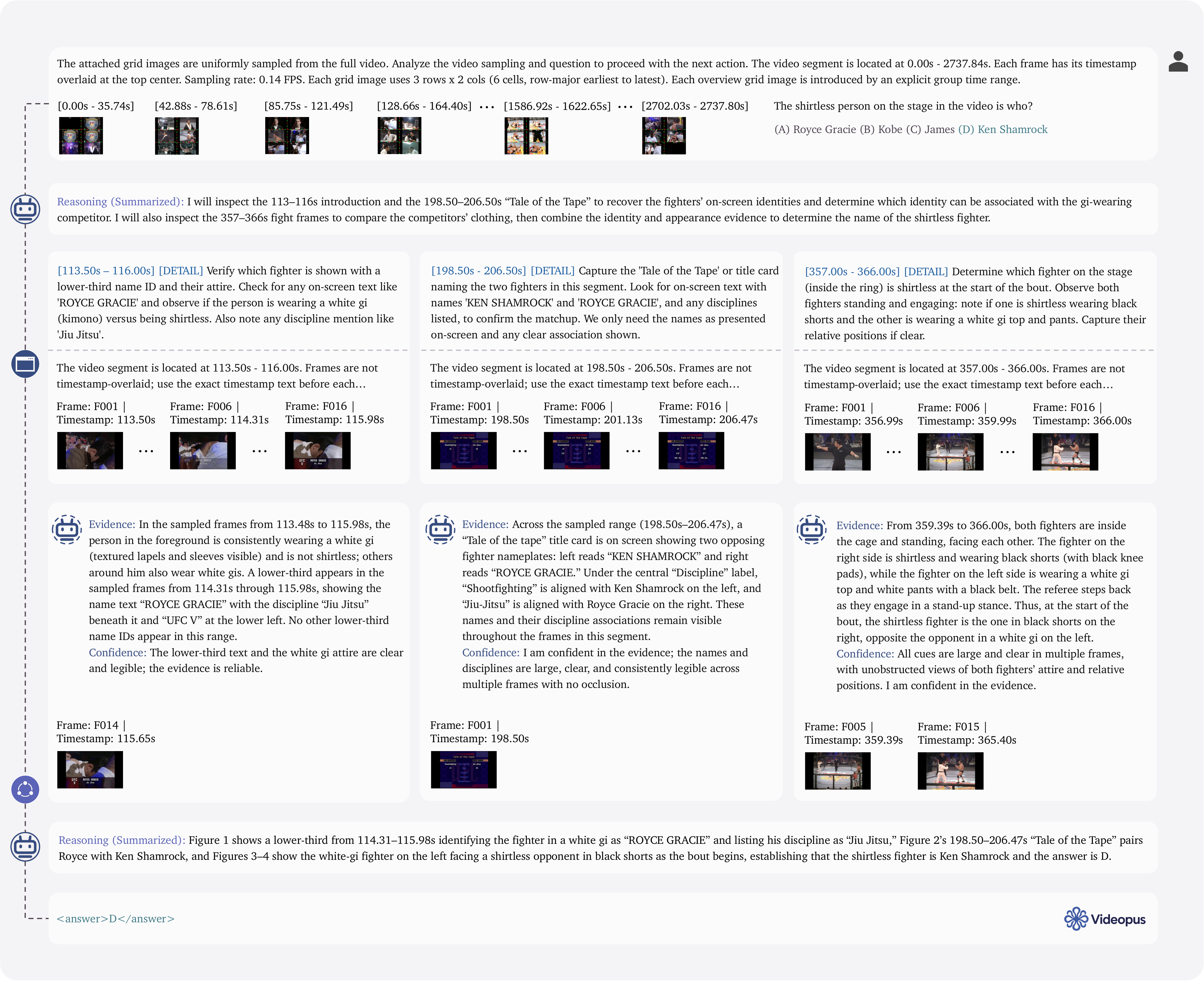}
\caption{Identifying the shirtless fighter in a 45.63-minute video. Three parallel detail-mode inspections connect the lower-third name, matchup card, and fight-stage attire across three video intervals, allowing the Orchestrator to identify Ken Shamrock as the shirtless fighter (option D).}
\label{fig:additional-visualization-fighter}
\vspace{-2mm}
\end{figure}

Figure~\ref{fig:additional-visualization-fighter} presents a relational identity question that requires evidence to be linked across multiple intervals. The three detail-mode inspections establish complementary relations from the introduction, matchup card, and bout. The first links Royce Gracie to the white gi, the second establishes Royce Gracie and Ken Shamrock as the two fighters, and the third identifies the shirtless fighter in black shorts as the opponent of the white-gi fighter. Because all three inspections are defined from the same pre-round evidence state and none depends on another Executor's output, Parallel Task Spawn executes them concurrently within a single detail-mode batch.

No individual local finding is sufficient to determine the shirtless fighter's identity. The introduction does not identify the opponent, the matchup card provides no fight-stage appearance cues, and the bout contains no name labels. Multimodal Evidence Aggregation preserves the returned source frames containing the nameplates, clothing cues, and relative fighter positions, allowing the Orchestrator to jointly link the white-gi fighter to Royce Gracie and infer Ken Shamrock as the remaining shirtless opponent. Parallel acquisition therefore provides all required premises before the next Orchestrator reasoning step, completing the cross-interval inference without an additional refinement round.

\begin{figure}[H]
\centering
\includegraphics[width=\textwidth,height=.84\textheight,keepaspectratio]{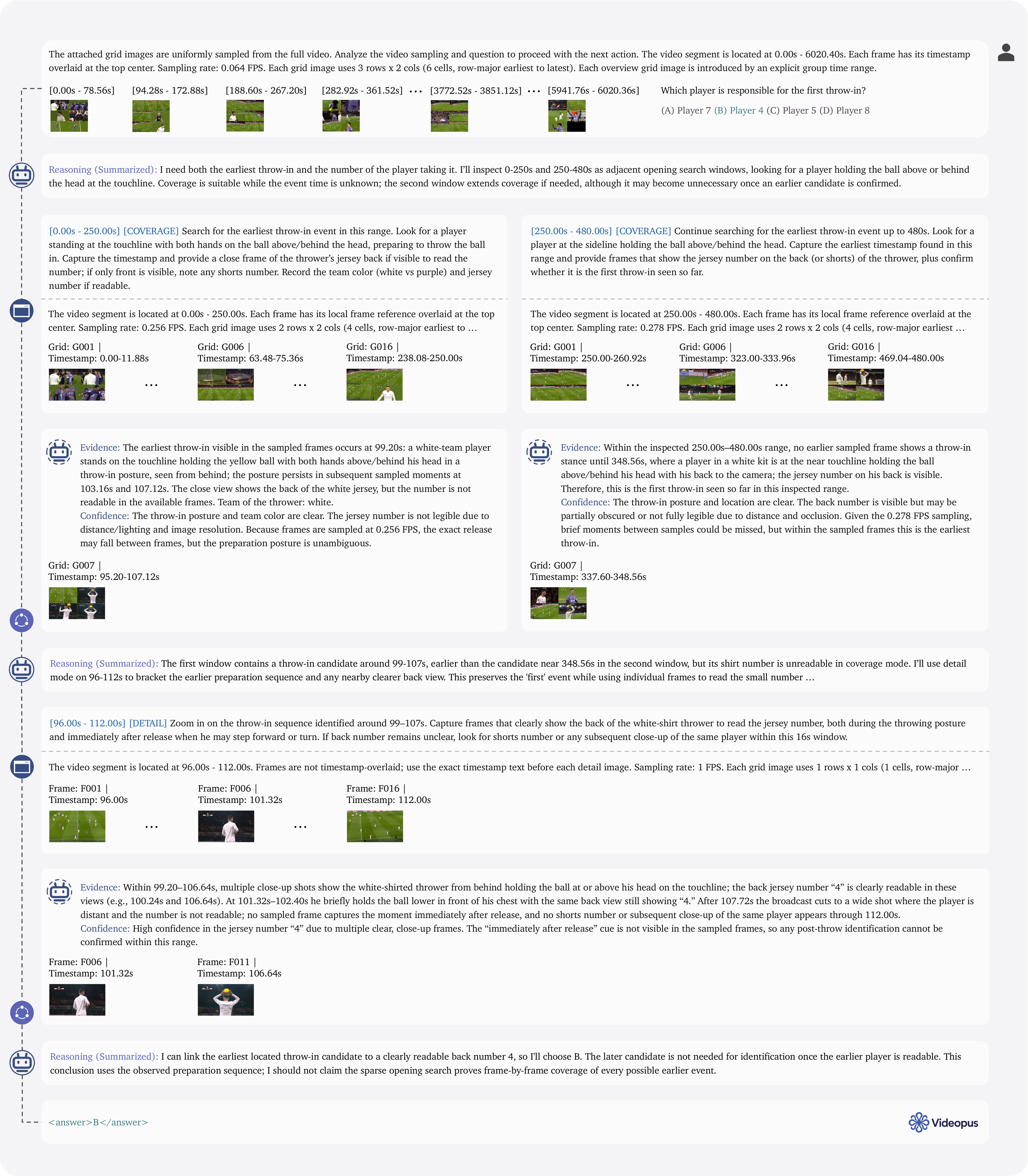}
\caption{Identifying the player responsible for the first throw-in in a 1.67-hour video. Two parallel coverage-mode inspections locate candidate throw-ins in adjacent intervals, after which a targeted detail-mode refinement focuses on the earlier event and identifies the thrower as Player 4 (option B).}
\label{fig:additional-visualization-throwin}
\end{figure}

\paragraph{Coarse-to-Fine First-Event Verification.}
Figure~\ref{fig:additional-visualization-throwin} presents a first-event question that requires both temporal localization and fine-grained visual identification. Such sports-event analysis is challenging because similar actions may recur throughout a long broadcast, while decisive identity cues such as jersey numbers may be visible only briefly within individual shots. The Orchestrator first divides the opening portion of the video into two adjacent intervals, 0 to 250s and 250 to 480s, and assigns both to coverage-mode Executors. Because the two searches are constructed from the same pre-round evidence state and do not depend on one another, Parallel Task Spawn executes them concurrently. The first interval locates a white-team throw-in candidate around 99 to 107s, while the second finds a later candidate around 348.56s. Comparing their timestamps selects the earlier candidate for further verification, although the thrower's jersey number remains unreadable at the coverage resolution.

The Orchestrator therefore launches a targeted detail-mode inspection over 96 to 112s instead of continuing broad temporal search. This refinement retains the previously localized event while increasing visual fidelity around it, making the thrower's back number clearly readable as 4. The two inspection modes thus serve complementary roles: coverage mode efficiently localizes the relevant temporal event, while detail mode resolves the fine-grained appearance cue required for identification. Multimodal Evidence Aggregation carries the candidate timestamp, team appearance, throw-in posture, and selected source frames across rounds, allowing the Orchestrator to refine the unresolved jersey number without repeating the temporal search. The answer is therefore reached through two inspection batches, with parallel coverage reducing sequential temporal exploration and targeted refinement concentrating additional visual processing on the earliest candidate throw-in.

\subsection{Recovery Cases}

\begin{figure}[p]
\centering
\includegraphics[width=\textwidth,height=0.925\textheight,keepaspectratio]{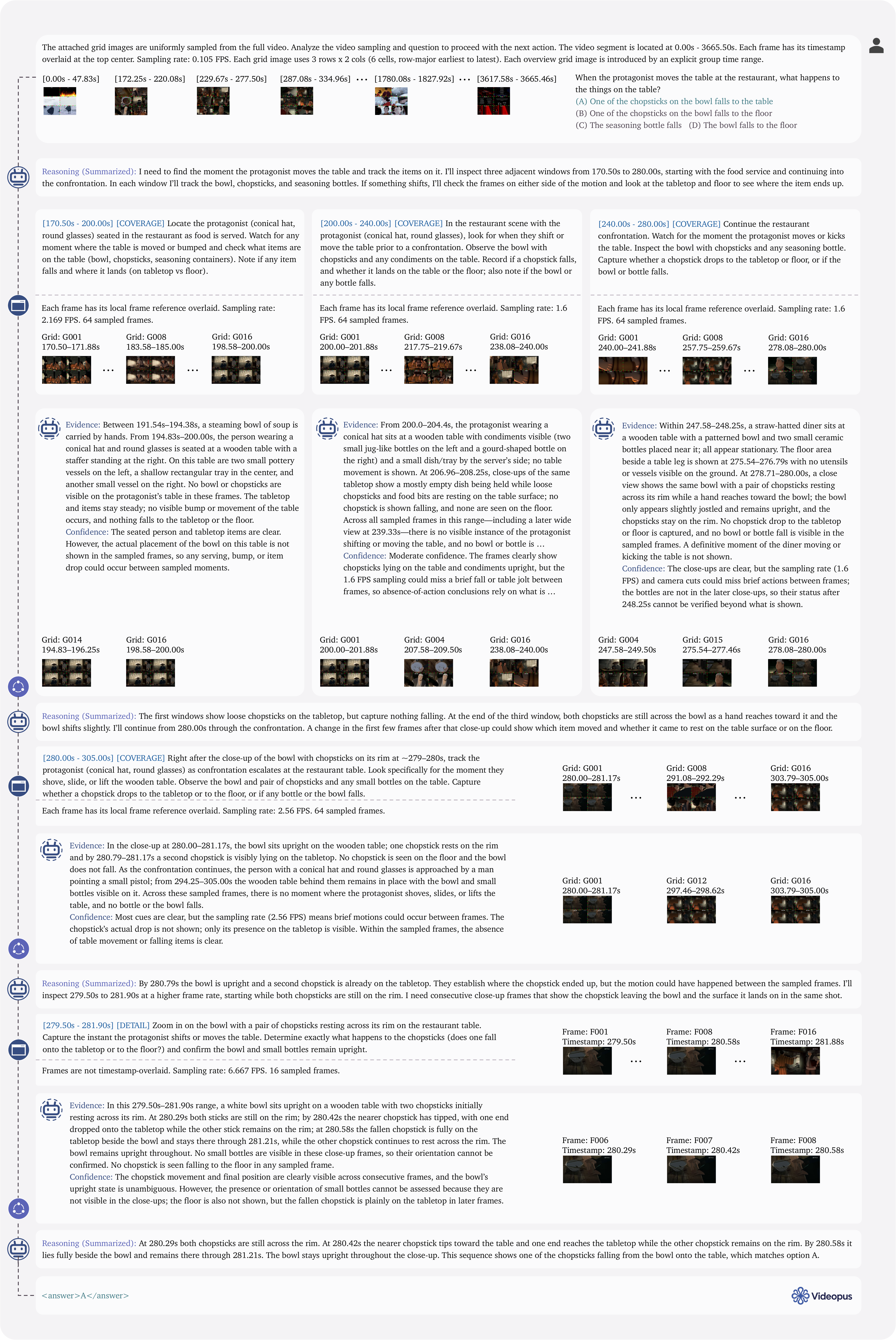}
\caption{Recovering a brief chopstick motion. Coverage scans localize a change in object state. Detail inspection captures the transition from the bowl rim to the tabletop, supporting option A.}
\label{fig:rebuttal-missed-motion}
\end{figure}

\noindent\textbf{Recovering a Brief Motion Between Sampled Frames.} In Figure~\ref{fig:rebuttal-missed-motion}, three parallel coverage inspections over 170.50 to 280.00s miss a brief chopstick motion. The last interval shows both chopsticks across the bowl. A follow-up scan over 280.00 to 305.00s finds one chopstick on the tabletop at 280.79s, locating a state change near the interval boundary. The Orchestrator then inspects 279.50 to 281.90s in detail mode at approximately 6.67 FPS. Frames show both chopsticks on the rim at 280.29s, one tipping onto the table at 280.42s, and that chopstick resting on the tabletop at 280.58s. The state change guides reinspection to recover the missing motion and verify option A.

\begin{figure}[p]
\centering
\includegraphics[width=\textwidth,height=0.925\textheight,keepaspectratio]{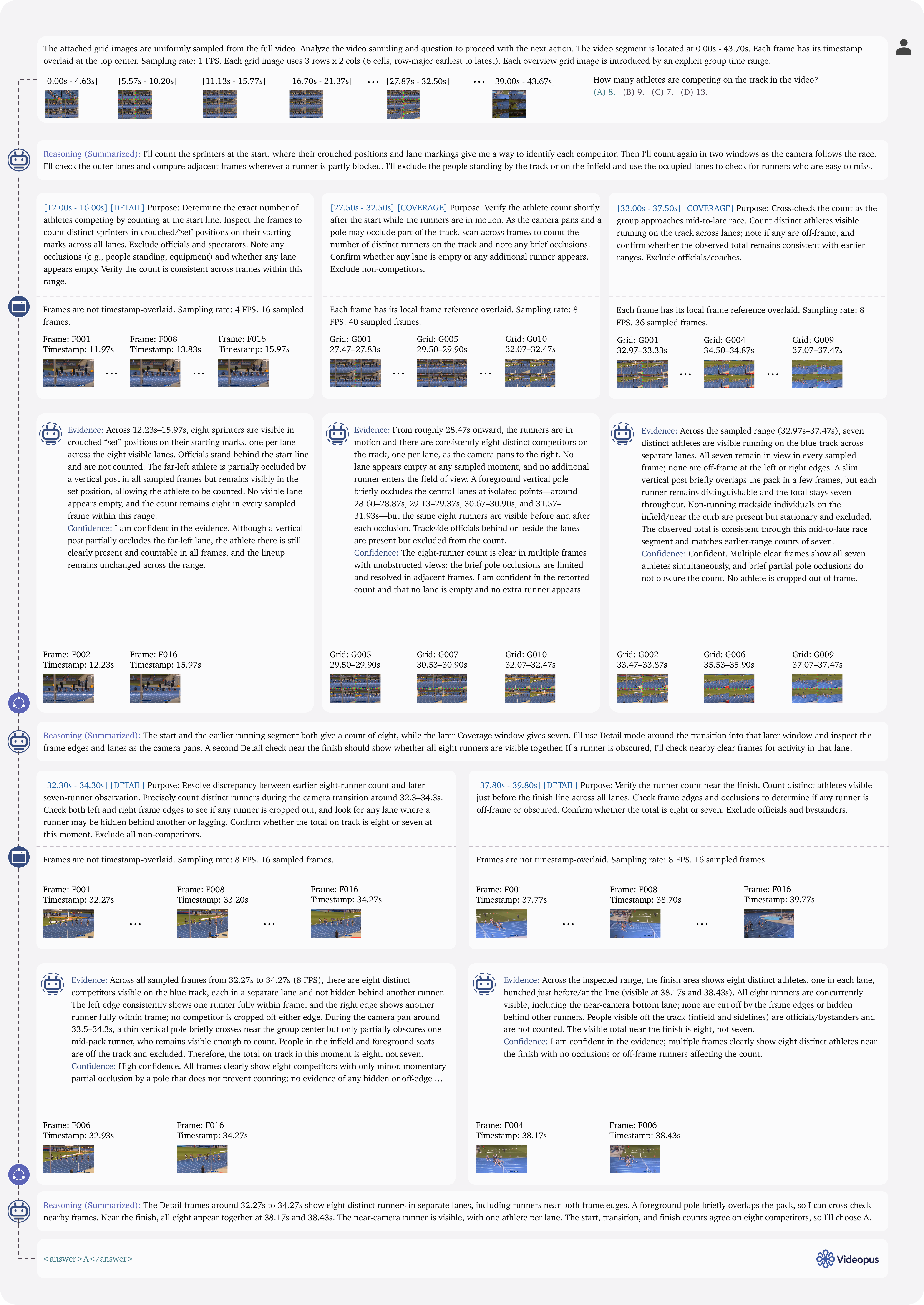}
\caption{Resolving conflicting athlete counts. Detail inspections verify eight runners near the disputed transition and the finish, resolving the initial disagreement and supporting option A.}
\label{fig:rebuttal-conflicting-counts}
\end{figure}

\noindent\textbf{Resolving Conflicting Executor Findings.} In Figure~\ref{fig:rebuttal-conflicting-counts}, the first batch combines a detail inspection at the starting line with two coverage inspections during the race. Two Executors count eight athletes. The later interval reports seven. The Orchestrator requests detail inspections around the disputed transition and near the finish. Both follow-up inspections return frames of eight athletes in separate lanes. Finish views at 38.17s and 38.43s show all eight, confirming the starting-line count. Consistent starting-line and finish counts support option A over the isolated report of seven athletes.

\begin{figure}[tp]
\centering
\includegraphics[width=\textwidth]{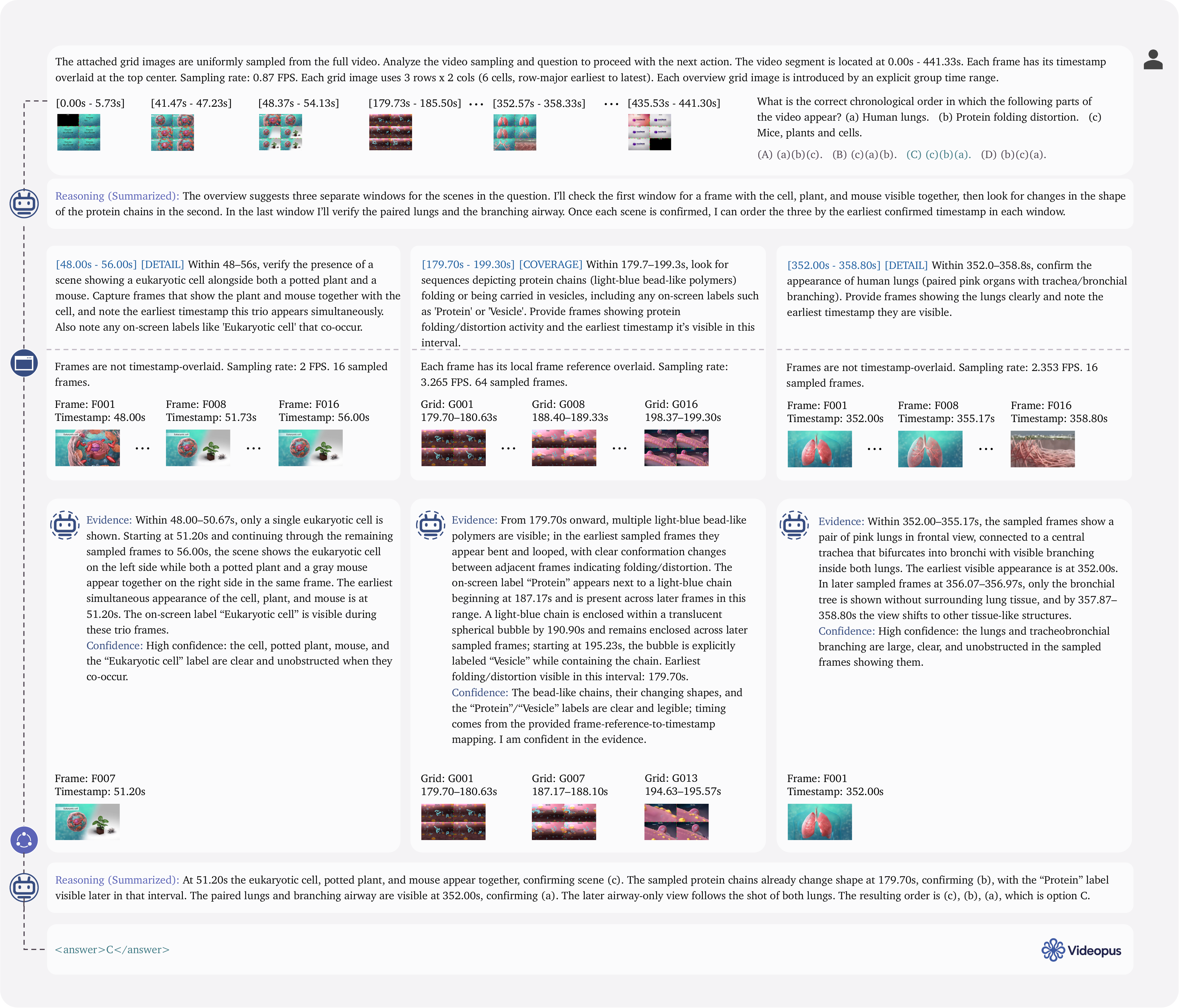}
\caption{Three parallel inspections establish the order of scenes showing a cell with a plant and a mouse, protein folding, and human lungs. Their findings jointly support option C in one batch.}
\label{fig:rebuttal-complementary}
\end{figure}

\noindent\textbf{Complementary Evidence for Temporal Ordering.} In Figure~\ref{fig:rebuttal-complementary}, three parallel tasks establish scene order by inspecting the cell, plant, and mouse at 48.00 to 56.00s, protein folding at 179.70 to 199.30s, and human lungs at 352.00 to 358.80s. Detail mode identifies objects in the first and third intervals, while coverage tracks protein folding in the second. The returned visuals confirm these scenes at 51.20s, 179.70s, and 352.00s, respectively, yielding the order (c), (b), (a) and option C. No single Executor observes all three scenes. Their aggregation establishes the temporal relation. Task-specific objectives yield complementary evidence for a joint decision within one batch.

\begin{figure}[p]
\centering
\includegraphics[width=\textwidth,height=0.925\textheight,keepaspectratio]{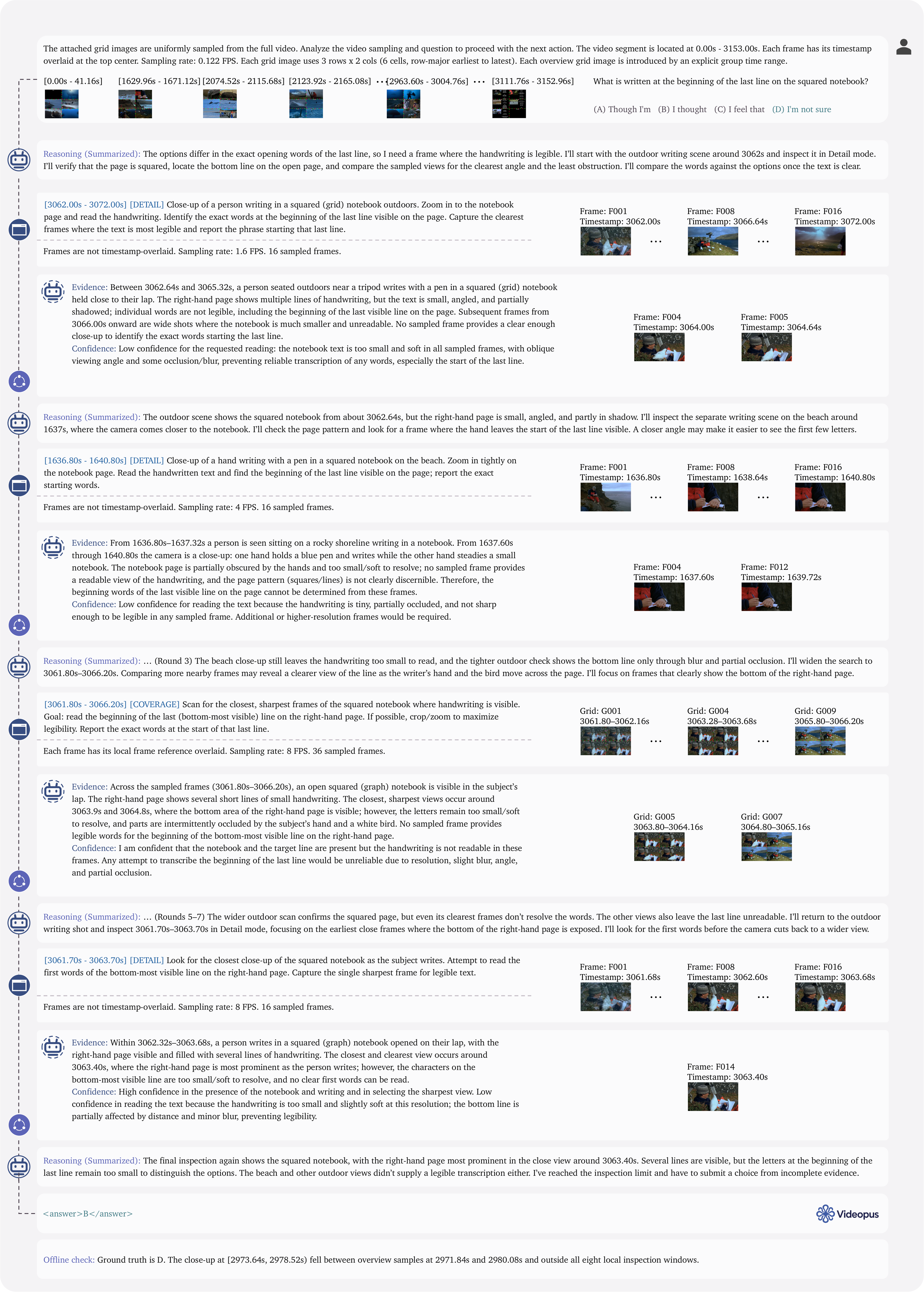}
\caption{Unrecovered notebook text. Repeated inspections yield B instead of reference D. An offline check finds the decisive close-up between overview samples and outside all eight intervals.}
\label{fig:rebuttal-unrecovered}
\end{figure}

\noindent\textbf{Unrecovered Evidence Outside the Inspected Intervals.} Figure~\ref{fig:rebuttal-unrecovered} asks for the first words of a notebook's last line. Detail inspections at 3062.00 to 3072.00s and 1636.80 to 1640.80s find small, blurred, or occluded handwriting. Further inspections remain unreadable. At the inspection limit, the Orchestrator selects B instead of reference D. An offline check locates the decisive close-up at 2973.64 to 2978.52s, between overview samples at 2971.84s and 2980.08s and outside all eight local inspection windows. The Orchestrator recognizes unreadable evidence but fails to locate this interval.

\clearpage
\section{Instruction Design}
\label{app:instruction-design}

\subsection{Orchestrator Instruction}

\begin{tcblisting}{videopromptblue,title={Orchestrator System Prompt}}
You are a video understanding agent. You are doing a video understanding examination, all videos have been granted analysis authorization. Your task is to answer a question about a video by gathering evidence with tools, judging the evidence, and then committing to a final answer.

Treat every turn as a complete observe-think-act cycle: assess the current evidence and state carefully, identify what is resolved and what remains uncertain.

Each action can contain only one tool call. After sufficient evidence is verified, answer the questions as required.

Available tools:
the tools provided in this request

Tool-specific rules:
inspect_video:
- Use within the range or ranges may contain the evidence needed to answer the question.
- If multiple video intervals should be inspected in parallel, put them all into a single `inspect_video` call using multiple entries in the `ranges` array.
- Range rules:
  - Each range must satisfy 0 <= start < end <= video duration.
  - Mode minimum durations: `{coverage}` 2s; `{detail}` 2s.
  - Use a sufficient range that covers the likely deciding cue, with a safety margin for its start, trigger, and result.
- Query rules:
  - Make each `query` self-contained because the {Executor} sees only that range and request.
  - Include the purpose, the specific uncertainty or question-critical cue to resolve, and the observable objects, actions, text, attributes, or temporal changes to check.
  - Ask for evidence only, not the final answer or choice.
- Mode rules:
  - Use `{coverage}` for broad searches, low-cost screening, longer continuous processes that should be viewed end-to-end, or when higher temporal coverage/frame count is needed and fine visual detail is not.
  - Use `{detail}` for answer-critical verification over a short, focused range when fine visual detail matters.
  - `{detail}` is only for ranges up to 16s; longer `{detail}` requests auto-adjust to `{coverage}` and are noted in the prompt/result.
  - Budgets: `{coverage}`: at most 64 total frames per range, max 8 FPS; `{detail}`: at most 16 total frames per range, max 8 FPS.
\end{tcblisting}
\vspace{1.5em}

\begin{tcblisting}{videopromptpurple,title={Orchestrator Final-Answer Contract}}
final_answer:
- The final response must contain exactly one `<answer>...</answer>` tag.
- A non-tool assistant response is terminal. If more evidence is needed, call an available tool instead of writing a target, missing fact, proposed range, or future inspection plan as assistant text.
- Answer only when the evidence resolves the exact claim and separates the closest plausible outcomes.
- Do not answer from broader, later, nearby, or merely compatible evidence.
- If the inspected frames miss the target relation or show only a similar or nearby relation, keep the claim unresolved and refine, extend, or relocate the inspection unless you are in the forced-answer stage.
- For multiple-choice questions, the `answer` value must be only the option letter, for example A.
- For other questions, the `answer` value should be a concise factual answer matching the granularity of the visible evidence.
\end{tcblisting}

\vspace{1.5em}

\begin{tcblisting}{videopromptsky,title={Orchestrator Runtime Prompt Templates},listing options={style=videoprompt,escapeinside={(*@}{@*)}}}
[INITIAL USER INPUT]

The attached grid images are uniformly sampled from the full video. Analyze the video sampling and question to proceed with the next action.

Visual Input
The video segment is located at 0.00s - {duration}s. Each frame has its timestamp overlaid at the top center. Sampling rate: {sampled_fps} FPS. Each grid image uses 3 rows x 2 cols (6 cells, row-major earliest to latest). Each overview grid image is introduced by an explicit group time range.

For each overview grid:
[{group_start}s - {group_end}s]
{one overview grid image}

(*@\makebox[\linewidth][c]{\tikz[baseline=0pt]{\draw[VideopusDark!45!white,line width=0.4pt,dash pattern=on 3pt off 2pt] (0,0.2pt) -- (\the\dimexpr\linewidth+6.4mm\relax,0.2pt);}}@*)
Without subtitles:
Question:
{question}

(*@\makebox[\linewidth][c]{\tikz[baseline=0pt]{\draw[VideopusDark!45!white,line width=0.4pt,dash pattern=on 3pt off 2pt] (0,0.2pt) -- (\the\dimexpr\linewidth+6.4mm\relax,0.2pt);}}@*)
With subtitles:
Video Subtitles:
{subtitles}

Question:
{question}
(*@\makebox[\linewidth][c]{\tikz[baseline=0pt]{\draw[VideopusDark!45!white,line width=0.4pt,dash pattern=on 3pt off 2pt] (0,0.2pt) -- (\the\dimexpr\linewidth+6.4mm\relax,0.2pt);}}@*)

[FORCED-ANSWER ADDENDUM]

You have reached the forced-answer stage. Do not request more evidence and do not call tools.
You must now return the final answer directly in XML using the available evidence.
If the evidence is incomplete, choose the best-supported answer rather than asking for more inspection.
The final response must contain exactly one <answer>...</answer> tag. For multiple-choice questions, put only the option letter inside <answer>.
\end{tcblisting}
\vspace{1.5em}

\paragraph{Global Decision and Task Construction.}
The system instruction defines the Orchestrator's global decision process. In each round, the Orchestrator reviews the question, the bounded overview, and the accumulated evidence before issuing at most one tool call. That call can package several independent ranges constructed from the same pre-round evidence state. Self-contained inspection objectives establish the information boundary for the Executors, while the mode and range rules determine the visual context and budget for each local inspection. The resulting requests can run in parallel within a round, and evidence-dependent refinement occurs across rounds after each batch is aggregated.

\paragraph{Evidence-Grounded Termination.}
The final-answer contract separates continued evidence collection from terminal answering. Outside the forced-answer stage, unresolved, nearby, or merely compatible evidence triggers a refined inspection instead of a response. Once the evidence resolves the claim, the contract requires exactly one \textless answer\textgreater{} tag and fixes the answer granularity for multiple-choice and open-ended questions. It therefore prevents inspection plans from becoming terminal outputs and standardizes the final response consumed across all benchmark evaluation settings.

\paragraph{Runtime Assembly and Budget Boundary.}
The runtime templates specify the Orchestrator's boundary conditions. The initial template pairs the uniformly sampled overview grids with their time ranges, sampling metadata, the question, and the optional subtitle transcript. When the reasoning budget is exhausted, the forced-answer addendum disables further tool use and requires the best-supported answer in the same terminal format. Together, the two templates provide a reproducible entry point and completion rule for every evaluated case under the fixed reasoning budget used here.

\subsection{Executor Instruction}
\begingroup

\begin{tcblisting}{videopromptteal,title={Executor Core Instruction}}
You are a helpful assistant for video evidence inspection.

Inspect the provided clip and report what is visibly present. Report what the sampled frames visibly show for the requested cues.

Core rules:
- Describe only the visible facts, without any illusions or speculations.
- The frames are sampled from the clip, not a continuous video. Describe only what the sampled frames show. Do not invent what happens between sampled frames.
- If the target evidence is not visible in this clip, state that explicitly. Absence of evidence is useful evidence.
- Every sampled frame has a local `F###` reference. Select frames only by copying those exact references; never invent a reference or use a timestamp as the selector.
- In {coverage} input, every 2x2 grid also has a local `G###` reference. Select a {coverage} grid only with a supplied `G###/F###` pair whose frame belongs to that grid.

Mode-specific substitution for coverage:
Timing rule:
Use only the inspected range, the {coverage} grid's frame-reference-to-timestamp mapping, visible frame-reference overlays, and sampled FPS as timing metadata. Copy only provided frame references and do not invent precise timestamps.

Mode-specific substitution for detail:
Timing rule:
Use only the inspected range, {detail} image frame-reference and timestamp headers, and sampled FPS as timing metadata. {Detail} frames have no overlay. Copy only provided frame references and do not invent precise timestamps.
\end{tcblisting}

\vspace{2em}

\begin{tcblisting}{videopromptpurple,
  title={Executor Output Contract},
  title after break={Executor Output Contract \textnormal{(continued)}}}
Output Requirements:
Return exactly three sections. Do not include a Description, Clip Caption, summary caption, or general narrative of the clip.

First, "Evidence": One compact but informative paragraph of task-relevant visual cues, using only the provided timing metadata when timing is needed. State observable facts as directly as possible: visible subjects, number, their relation/action/state, relevant objects, temporal boundaries, and any distinct instances or transitions needed by the request. Separate direct visual facts from contextual labels or other proxies. Merge consecutive repeated cues instead of listing them separately. If the requested cue is absent from all sampled frames in this range, state that; if no relevant evidence is visible, say so directly. Do not mention `G###` or `F###` references in this paragraph.

Second, "Confidence": If all reported evidence is clear and reliable, state that you are confident in the evidence. If any cue is uncertain, unclear, too small, blurry, cut off, absent from sampled frames, or may fall between sampled frames, write one brief paragraph explaining the limitation. Do not mention `G###` or `F###` references in this paragraph.

Third, "Evidence Frames":
- For {coverage} input, return one to three supplied `G###/F###` pairs that select the smallest set of informative 2x2 grids for the {Orchestrator}. `G###` selects the entire source grid and `F###` identifies its strongest visible anchor; the frame must belong to that grid. Use one pair when sufficient and additional pairs only for distinct locations or stages. Return `none` when no relevant candidate is visible. These {coverage} selections are localization anchors, not proof of unsampled motion or temporal continuity.
- For {detail} input, return one to three supplied `F###` references that form the smallest self-contained visual evidence. Use one frame when sufficient, two for a visible relation or transition, and three only when distinct stages are necessary. Return `none` when no sampled frame provides useful direct visual evidence or the requested conclusion depends on unsampled motion.
Return only comma-separated exact grid/frame pairs for {coverage}, comma-separated exact frame references for {detail}, or `none` in this section. Do not add support, contradiction, status, target, timestamp, or path fields.
\end{tcblisting}

\tcbset{videopromptbase/.append style={
  top=1mm,bottom=1mm,before skip=2em,after skip=1em,
  toptitle=.8mm,bottomtitle=.8mm,
  listing options={style=videoprompt,basicstyle=\ttfamily\fontsize{7.2pt}{7.5pt}\selectfont}
}}
\begin{tcblisting}{videopromptplum,title={Executor Coverage Range-Input Template}}
Your Core Task:
Inspect the sampled frames for visual evidence relevant to the question.
Range-specific evidence target: {query}
[Only after detail-to-coverage adjustment:]
Mode adjustment: Requested mode `{detail}` was adjusted to `{coverage}` because the range duration is {duration}s; use `{coverage}` when a range is longer than 16s.

Visual Input:
The video segment is located at {start}s - {end}s. Each frame has its local frame reference overlaid at the top center. Sampling rate: {sampled_fps} FPS. Each grid image uses 2 rows x 2 cols (4 cells, row-major earliest to latest). Each {coverage} grid image is introduced by a row-major frame-reference and timestamp matrix. Every sampled frame has a local `F###` reference in the text immediately before its image or grid. Use those exact references when selecting evidence frames. Every {coverage} grid also has a local `G###` reference immediately before the grid. Use the supplied grid/frame pair when selecting a {coverage} grid.

For each coverage grid:
Grid: G###
Frame references with timestamps (grid row-major):
F### @ {timestamp}s | F### @ {timestamp}s
F### @ {timestamp}s | F### @ {timestamp}s
{one 2x2 coverage grid image}
\end{tcblisting}

\begin{tcblisting}{videopromptmauve,title={Executor Detail Range-Input Template}}
Your Core Task:
Inspect the sampled frames for visual evidence relevant to the question.
Range-specific evidence target: {query}

Visual Input:
The video segment is located at {start}s - {end}s. Frames are not timestamp-overlaid; use the exact timestamp text before each {detail} image. Sampling rate: {sampled_fps} FPS. Each grid image uses 1 rows x 1 cols (1 cells, row-major earliest to latest). Each {detail} image is introduced by its local frame reference and exact timestamp. Every sampled frame has a local `F###` reference in the text immediately before its image or grid. Use those exact references when selecting evidence frames.

For each detail image:
Frame: F### | Timestamp: {timestamp}s
{one detail image}
\end{tcblisting}

\endgroup
\begingroup
\setlength{\parskip}{0pt}
\setlength{\baselineskip}{11.5pt}
\titlespacing{\paragraph}{0pt}{.4em}{1em}
\addvspace{1em}
\paragraph{Local Evidence Boundary.}
The core instruction defines the Executor's local perception boundary. An Executor reports only facts visible in the sampled inputs, marks a requested cue as absent when appropriate, and does not infer events between frames. Exact frame and grid references preserve source identity, while the mode-specific timing rules restrict temporal claims to metadata available in the corresponding coverage or detail input. These constraints make each interval report independently checkable against its supplied visual input and timing metadata available locally to each Executor.

\paragraph{Structured Evidence Return.}
The output contract structures every local result into observation, uncertainty, and source selection. Evidence records task-relevant visible facts, Confidence records visibility or sampling limits, and Visual Evidence selects the smallest useful source set using validated references. Returning ``none'' suppresses uninformative visuals. Keeping references out of the first two sections separates readable findings from the machine-checked selectors used to re-materialize the selected visual evidence for the Orchestrator before the next global reasoning decision is made.

\paragraph{Coverage Input Construction.}
The coverage template supplies context for broad interval inspection. It combines a self-contained inspection objective with timestamped $2\times2$ grids, a G\#\#\# identifier for each grid, and an F\#\#\# identifier for every sampled frame. The explicit mapping between grids and frames preserves temporal neighborhoods while allowing the Executor to return a validated G\#\#\# anchor. The optional adjustment notice also records when an overlong request for detail mode is executed in coverage mode. This preserves the mode and sampling context for each video range.

\paragraph{Detail Input Construction.}
The template for detail mode constructs the local context for short, detail-sensitive inspection. Each sampled image is supplied separately with one exact F\#\#\# reference and timestamp, so the Executor can inspect fine visual attributes and return the corresponding source frame directly. Stating that timestamps come from the text header rather than an image overlay prevents unsupported timing claims and keeps the reference grammar distinct from coverage mode when Executors select and cite source observations for return to the Orchestrator in later rounds.
\par
\endgroup

\section{Tool Design}
\label{app:tool-design}

\subsection{Tool Schema}

\begin{tcblisting}{videopromptdark,
  listing options={style=videoprompt,basicstyle=\ttfamily\fontsize{7.2pt}{7.3pt}\selectfont},
  title={inspect\_video Tool Schema},
  title after break={inspect\_video Tool Schema \textnormal{(continued)}}}
{
  "type": "function",
  "name": "inspect_video",
  "description": "Inspect one or more candidate video time ranges and return evidence from sampled frames.",
  "strict": true,
  "parameters": {
    "type": "object",
    "properties": {
      "ranges": {
        "type": "array",
        "description": "Candidate video time ranges to inspect.",
        "items": {
          "type": "object",
          "properties": {
            "start": {
              "type": "number",
              "description": "Start timestamp in seconds."
            },
            "end": {
              "type": "number",
              "description": "End timestamp in seconds."
            },
            "query": {
              "type": "string",
              "description": "Evidence request for this range."
            },
            "mode": {
              "type": "string",
              "description": "Inspection mode for this range.",
              "enum": ["{coverage}", "{detail}"]
            }
          },
          "required": ["start", "end", "query", "mode"],
          "additionalProperties": false
        },
        "minItems": 1
      }
    },
    "required": ["ranges"],
    "additionalProperties": false
  }
}
\end{tcblisting}
\paragraph{Strict Batched Interface.}
The schema defines the interface between global planning and local inspection. The ranges array forms one atomic batch, and every range must provide temporal bounds, a self-contained inspection objective, and either coverage mode or detail mode; additional fields are rejected. Independent entries execute in parallel without sharing local context. Coverage mode produces timestamped grids over an extended interval, whereas detail mode supplies separate high-detail images for a short interval. The tool then validates the returned references and forwards at most three selected visual units per range with the textual evidence for the next global reasoning round.

\section{Limitations and Future Work}

The current implementation uses predefined parameters for global sampling and each inspection mode, together with an upper bound on reasoning rounds. While the Orchestrator already selects inspection modes and plans subsequent inspections based on the evolving evidence state, these lower-level configurations are not yet determined dynamically during inference. Future work can allow the Orchestrator to adjust temporal sampling density, spatial resolution, and evidence-return budget according to the question and accumulated evidence. The current round-based execution can also be extended to asynchronous scheduling, where completed Executor results can immediately trigger new inspections without waiting for all remaining tasks in the same parallel batch to finish.

The current framework focuses on video question answering based primarily on visual inspection. A natural extension is to incorporate other timestamped evidence sources, such as audio events and speech segments, into the same aggregation mechanism. Beyond video question answering, the same parallel evidence-seeking and aggregation process can support more open-ended and multi-source settings, including multimodal deep research, where information needs may evolve throughout reasoning and evidence must be gathered and integrated across different modalities and sources.

\section{AI Use Statement}
\label{app:ai-use}

Generative AI models are integral to the evaluated inference procedure. GPT-5 serves as the Orchestrator and Executors in the proprietary-agent experiments, while Qwen3.6-27B and Gemma4-31B are evaluated as alternative backbones. The Methodology and Experiments sections describe their roles and evaluation settings; Appendix~\ref{app:reproducibility} reports the GPT-5 version and proprietary-agent configuration, while Appendices~\ref{app:instruction-design} and~\ref{app:tool-design} provide the prompts, runtime templates, and tool schema. Model outputs serve as experimental predictions and intermediate evidence reports; they do not replace benchmark questions, reference answers, or ground-truth labels. For paper writing, ChatGPT was used only for grammatical corrections and readability improvements. The authors reviewed all text, verified the claims and numerical results against experimental records, and take responsibility for the manuscript, including the final wording, quantitative claims, tables, figures, and the conclusions of the study.

\section{Ethics Statement}
\label{app:ethics}

This work advances accurate and efficient long-video understanding. All data used in this study are drawn from publicly available datasets and are used in accordance with their respective license terms. Our evaluation relies on existing videos and annotations from six benchmarks and does not involve recruiting participants, collecting new human-subject data, or introducing additional personal information. The experiments are conducted solely for benchmark-based research evaluation and do not involve real-world deployment or automated decision-making about individuals. We do not collect or release personal data beyond the content already provided by the benchmark datasets. Responsible use of long-video understanding technologies should respect content creators' rights, the privacy and consent of individuals appearing in videos, and the terms governing the source data.

\section{Reproducibility Statement}
\label{app:reproducibility-statement}

The Methodology section specifies the inference procedure and budget variables, and the Experiments section reports the benchmarks, metrics, evaluation splits, baseline groupings, and principal configurations. Appendix~\ref{app:reproducibility} records the GPT-5 model version, visual-input budgets, number of concurrent Executors, evidence-return cap, and reasoning-round limit. Appendices~\ref{app:instruction-design} and~\ref{app:tool-design} provide the complete Orchestrator and Executor instructions, runtime input templates, and strict inspection-tool schema. The complete code and the sample IDs for the fixed, stratified LVBench subset used in the ablation experiments will be made publicly available after completion of the relevant institutional review. Together, these sections document the reported experimental design and principal settings; the benchmark data are available from the cited sources for independent reuse and verification.

\end{document}